\documentclass{midl}

 \jmlrvolume{-- Under Review}
\jmlryear{2027}
\jmlrworkshop{Full Paper -- MIDL 2027 submission}
\editors{Under Review for MIDL 2027}

\usepackage{booktabs} %< for \toprule, \midrule, \cmidrule and \addlinespace
\usepackage{afterpage} %< for the full-page tables of the appendix, set right after the page that cites them
\usepackage{xspace}

\makeatletter
\DeclareRobustCommand\onedot{\futurelet\@let@token\@onedot}
\def\@onedot{\ifx\@let@token.\else.\null\fi\xspace}
\def\etal{\emph{et al}\onedot}
\makeatother

\usepackage{array} %< for \arraybackslash (ragged columns of the notation table)
\newsavebox{\widetablebox}
\newcommand{\fitwidth}[1]{\sbox{\widetablebox}{#1}%
  \ifdim\wd\widetablebox>\linewidth
    \GenericWarning{}{LaTeX Warning: a table of width \the\wd\widetablebox\space is scaled down to the line width}%
    \resizebox{\linewidth}{!}{\usebox{\widetablebox}}\else\usebox{\widetablebox}\fi}

\newcommand{\figpdf}[2][\linewidth]{\includegraphics[width=#1]{#2}}

\title[Ixtli]{Ixtli: Thumbnail-Guided Tile Selection for Efficient Whole-Slide Image Classification}

\midlauthor{\Name{Dagoberto Pulido-Arias\nametag{$^{1}$}},
 \Name{Mason Cleveland\nametag{$^{1}$}},
 \Name{Diana Mindroc-Filimon\nametag{$^{1}$}},
 \Name{Tom Bisson\nametag{$^{1}$}},
 \Name{Rebecca Henderson\nametag{$^{2}$}},
 \Name{Kenneth Landgraf\nametag{$^{3}$}},
 \Name{Jose Jeronimo\nametag{$^{4}$}},
 \Name{Philip E. Castle\nametag{$^{4}$}},
 \Name{Ali Brown\nametag{$^{3}$}},
 \Name{Jane Brock\nametag{$^{1}$}},
 \Name{Harshabad Singh\nametag{$^{1}$}},
 \Name{Kawther Abdilleh\nametag{$^{5}$}},
 \Name{Anthony J. Iafrate\nametag{$^{1}$}},
 \Name{Adrian V. Dalca\nametag{$^{1,6}$}},
 \Name{Albert E. Kim\nametag{$^{1}$}},
 \Name{Christopher P. Bridge\nametag{$^{1}$}}\\
\addr $^{1}$\,Massachusetts General Hospital, Harvard Medical School, Boston, MA, USA;
 $^{2}$\,University of Alabama at Birmingham, Birmingham, AL, USA;
 $^{3}$\,American Society for Clinical Pathology, USA;
 $^{4}$\,National Cancer Institute, National Institutes of Health, Bethesda, MD, USA;
 $^{5}$\,Pancreatic Cancer Action Network, USA;
 $^{6}$\,Massachusetts Institute of Technology, Cambridge, MA, USA}

\begin{document}
\maketitle
\begin{abstract}
Multiple instance learning (MIL), the standard approach for pathology whole-slide image (WSI) classification, requires an encoder to process every tile within a WSI.  As WSIs generally possess thousands of tiles, a limitation of MIL is its high computational cost, which is dominated by feature extraction over every tile.  This makes deployed MIL models slow and expensive, and limits their use where high-end GPUs are scarce.  Here, we introduce Ixtli, which chooses the tiles to encode from a single pass of a lightweight U-Net over the low-resolution slide thumbnail.  A differentiable relaxation of top-$k$ selection allows the tile selector and classifier to be jointly trained.  Across six datasets spanning biomarker prediction, cancer subtyping, and metastasis detection, Ixtli matched or exceeded full-bag AUROC on five while encoding only 256 tiles per slide. For slides of about 10{,}000 to 15{,}000 tiles, this is fewer than 3\% of the tiles, which reduced compute by 37- to 58-fold and cut CPU-only inference from 23 hours to 21 minutes per slide.  Our results show that Ixtli advances the accuracy-efficiency Pareto frontier of WSI classification and offers a practical step towards deploying computational pathology tools where compute is limited.  Code and folds for all public datasets are at \url{https://github.com/PREMIS-Lab/ixtli-MIDL}.
\end{abstract}

\section{Introduction}
\label{sec:intro}

Multiple instance learning (MIL), the standard method for whole-slide image (WSI) classification, divides each WSI into a bag of tiles, encodes each tile with a pretrained encoder, and aggregates the resulting feature vectors into a single slide-level representation~\cite{campanella2019clinical,ilse2018attention,lu2021clam}.
Foundation encoders trained on millions of pathology images~\cite{lu2024conch,chen2024uni,zimmermann2024virchow2} have enabled accurate WSI classification across a broad range of diagnostic and therapeutic tasks.  However, this accuracy comes at a substantial computational cost because conventional MIL requires encoding every tile before aggregation.  For an average TCGA-BRCA WSI of 14,784 tiles at $20\times$ magnification~\citep{tcga2012brca}, feature extraction takes about three minutes on an A100 GPU and nearly a day on three CPU cores (\sectionref{sec:cost}).  Furthermore, using a remote GPU entails transferring multi-gigabyte files.

This computational cost is prohibitive in clinical settings that lack access to expensive, high-end GPUs, particularly in low- and middle-income countries (LMICs).  In LMICs, deep learning-based tools are gaining traction as a way to broaden access to comprehensive pathology services~\cite{pulido2025espwa}.  Yet these are also the settings where the computing infrastructure that such tools require~\cite{mollura2020ai} are least available.  In these settings, model efficiency may determine whether deployment is feasible at all.  Even in well-resourced hospitals, computationally intensive inference adds hardware cost and energy use~\cite{vafaeisadr2024emissions}.  Reducing these demands is needed to make computational pathology more practical for clinical use.

One way to reduce both computational cost and data transfer is to encode fewer tiles.  Many tiles in a WSI are redundant and/or irrelevant to a given task.  We ask whether informative tiles can be found from the low-magnification thumbnail, which is stored in common WSI file formats~\cite{goode2013openslide}, before any high-magnification tiles are retrieved and encoded.  In previous work~\cite{pulidoarias2026thumbnail}, we demonstrated the feasibility of thumbnail-based selection using a post hoc selector for a frozen classifier.

\begin{figure}[t]
  \centering
  \figpdf[0.9\textwidth]{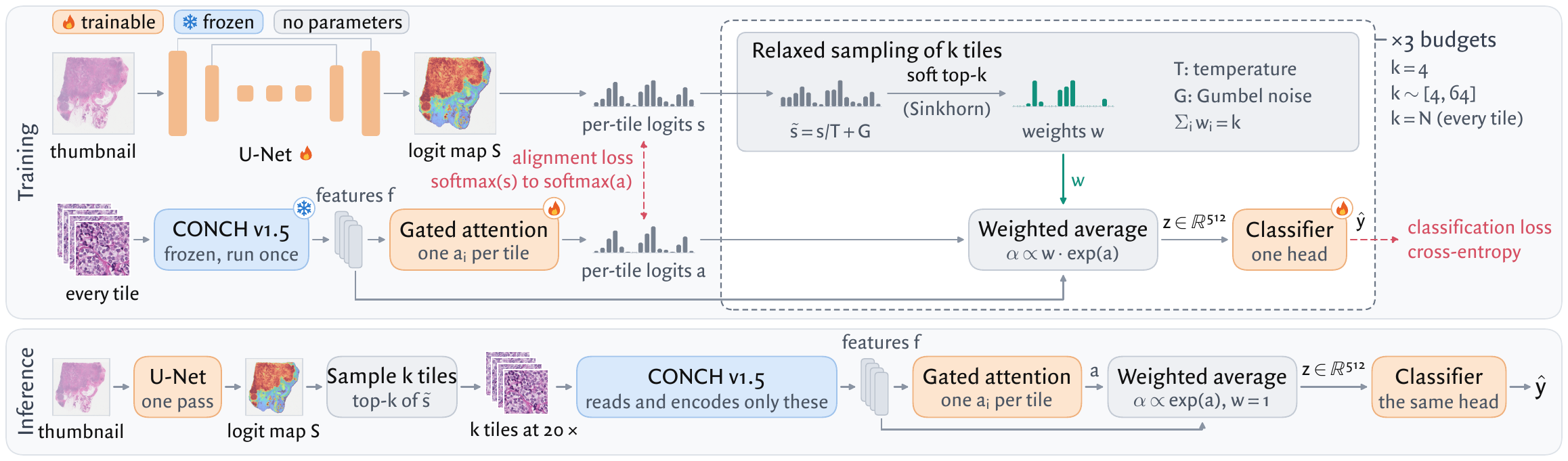}
  \caption{\textbf{Ixtli in training and at inference.}
  In training, relaxed selection weights $w$ are generated for three budgets (4 tiles, a random $k$ in $[4, 64]$, and every tile).
  At inference, one sample of $k$ tiles is selected, read from the slide, and encoded.}
  \label{fig:method}
\end{figure}
Here, we build on that work and introduce Ixtli\footnote{Intelligent eXploration of Tissue for Learning and Inference; in Nahuatl, \emph{ixtli} also means inner essence.}, a thumbnail-guided approach that jointly trains the tile selector and classifier to substantially reduce inference costs.  Our contributions are as follows.  First, Ixtli uses a U-Net to identify informative tile locations from the thumbnail, which allows only a small subset of tiles to be encoded and classified with an attention-based MIL (ABMIL) head (\figureref{fig:method}).  Second, tile selection is a discrete operation through which gradients cannot reach the selector.
To address this, we soften the selection during training with an optimal-transport soft top-$k$~\cite{xie2020topk}, which allows the selector and classifier to be trained jointly.  Third, we compare Ixtli with eight full-bag models and six competing efficient MIL methods on six datasets.  Encoding 256 tiles per slide, which reduces compute by up to 58 times and data transfer by 27 times, Ixtli matched or exceeded the AUROC of full-bag ABMIL on five datasets and had the highest of the efficient methods on four.
%An additional loss function aligns thumbnail scores and the classifier attention.
%The selector thus learns from the classifier it feeds, and at inference it sees only the thumbnail.
\section{Related Work}
\label{sec:related}

\paragraph{MIL for WSIs.}
Recent advances in MIL have introduced more expressive attention mechanisms to identify informative tiles~\cite{ilse2018attention,lu2021clam,zhang2024acmil}, modeled relationships between tiles~\cite{li2021dsmil,shao2021transmil}, and split each slide into pseudo-bags to increase the number of training examples~\cite{zhang2022dtfd}.
However, all of these methods encode every tile before deciding which tiles matter. With large pathology foundation encoders~\cite{xu2024gigapath,ding2025titan}, feature extraction accounts for nearly all of inference compute.
%, which are much larger than the ImageNet networks they replaced, this encoding accounts for nearly all inference computation.
% Ixtli keeps the ABMIL aggregator but makes inference practical by reducing the number of tiles that reach the encoder.

\paragraph{Improving efficiency for WSI classification.}
Previous methods to reduce the inference cost include selecting subsets of tiles using efficient screening networks run on each tile (ADMIL, \citealp{stothers2026admil}; EAGLE, \citealp{neidlinger2026eagle}) or from a lower magnification of the WSI (ZoomMIL, \citealp{thandiackal2022zoommil}; HDMIL, \citealp{dong2025hdmil}; ATS, \citealp{katharopoulos2019ats}; \citealp{pulidoarias2026thumbnail}).
An alternative approach skips tile selection and classifies the WSI from lower-magnification tiles, with knowledge distilled from high-resolution representations during training (LRMIL, \citealp{shin2026lrmil}).

However, these methods have limitations.  First, several tile selection-based methods do not train the selector jointly with the classifier, which limits the accuracy of the end-to-end model (HDMIL, ADMIL, EAGLE), while other works overcome this with differentiable relaxations (ZoomMIL) or gradient estimators (ATS) of the selection process. Second, ADMIL and EAGLE reduce computation with a lightweight screening network but still load and decompress every high-resolution tile, even though only a subset is ultimately passed through the foundation encoder. This limits their effectiveness when network bandwidth is a key bottleneck.  Third, ZoomMIL, HDMIL, and LRMIL run a tile-based model over lower-magnification tiles (e.g.\ $5\times$ tiles), which is sometimes itself an expensive tile encoder (ZoomMIL and LRMIL). These repeated tile-level model invocations limit potential compute savings.  For the selection methods, they also limit the spatial context available to the selection network. In contrast, Ixtli uses a single pass of a lightweight, fully-convolutional network (U-Net) over the slide thumbnail and trains the selector jointly with the classifier.\looseness=-1

Attention sampling (ATS; \citealp{katharopoulos2019ats}) is the closest prior approach. Like Ixtli, ATS runs a fully-convolutional network on a low-magnification image to produce a dense attention map, samples high-resolution tiles from this map, and trains the network jointly with the classifier.  However, ATS was developed for natural images, and its pathology experiments were preliminary and predate modern encoders. Furthermore, its prediction averages the sampled features using weights from the low-magnification attention map alone. As a result, the high-resolution features cannot change how much each tile contributes to the prediction. In Ixtli, the ABMIL aggregator re-weights the selected tiles based on their high-magnification features.\looseness=-1

\paragraph{Differentiable top-$k$ selection.}
Continuous relaxations make discrete operations differentiable. They were first developed for a single categorical choice~\cite{jang2017gumbel,maddison2017concrete} and later extended to subsets of $k$ items~\cite{xie2019subset} using the Gumbel-top-$k$ trick~\cite{kool2019stochastic}.
Related work has also used relaxations of the top-$k$ operator to select image patches.
For instance, \citet{cordonnier2021patch} trained a scoring network on a downscaled image jointly with the network that processes the selected patches, and ZoomMIL uses the same approach for WSIs.
\citet{xie2020topk} formulated top-$k$ selection as an optimal transport problem, and \citet{mena2018learning} combined a Sinkhorn relaxation with Gumbel noise to sample permutations.

\section{Method}
\label{sec:method}

%Multiple techniques are required to allow training this model effectively using backpropagation: 1) the sampling process is relaxed to ensure differentiability, giving ``soft'' tile selection indicators, which 2) the attention head is adapted to incorporate, 3) the model is trained with multiple tile budgets ($k$) on each iteration using parallel branches, and 4) an alignment loss is used to explicitly align the tile selector network's output with the high attention tiles of the attention head.

\paragraph{Setup and notation.}

We assume that each WSI, $X \in \mathbb{R}^{H \times W \times 3}$, is preprocessed to remove background regions then divided into $N$ square tiles. Each WSI is accompanied by a low-resolution thumbnail with a known spatial relationship to the full-resolution WSI. We resize the thumbnail to $X_{\mathrm{thumb}} \in \mathbb{R}^{1024 \times 1024 \times 3}$, stretching the shorter dimension. In this way, a $256 \times 256$ px tile at $20\times$ magnification, as used in our experiments, covers three to eleven thumbnail pixels along the slide's long side (5th to 95th percentile over the slides of the six datasets).
Each slide is accompanied by a classification label $y$ that is available for training data and that we wish to predict from test cases.
Following prevailing MIL methodology \cite{lu2021clam,ilse2018attention,li2021dsmil}, we use a frozen tile encoder to generate feature vectors $\mathbf{f}_i \in \mathbb{R}^d$ for each tile, $i \in \lbrace 1, 2,\ldots, N\rbrace$, independently.
These feature vectors are pre-computed for all tiles in the training and validation sets.

\paragraph{Tile selector network.}
The tile selector network consists of a U-Net~\cite{ronneberger2015unet} with a ResNet-34 encoder~\cite{he2016resnet} initialized from ImageNet~\cite{deng2009imagenet} and a decoder  with a linear output activation trained from random initialization.
It maps the thumbnail to a map of selection logits at a fixed, lower resolution, giving $S \in \mathbb{R}^{336 \times 336}$.
Logits are associated with tiles using spatial nearest-neighbor matching, i.e.\ a tile whose top-left corner is positioned at pixel $(x_i, y_i)$ is associated with selection logit $s_i = S[\lfloor 336\, y_i / H \rfloor, \lfloor 336\, x_i / W \rfloor]$.
With $336 \times 336$ locations, the logit map has more locations than there are tile positions on most slides, so nearly every tile has a location of its own.

\paragraph{Sampling \texorpdfstring{$k$}{k} tiles.}

Given a flattened list of selection logits $\lbrace s_i \rbrace_{i=1}^{N}$ assigned to the foreground tiles, the goal of the tile selection step is to approximate the process of sampling $k \ll N$ tile indices without replacement with a probability controlled by $s$ while allowing for backpropagation to the tile selection network.
Our methodology closely follows the SOFT top-$k$ operator of \citet{xie2020topk}, which approximates top-$k$ selection as an entropy-regularized optimal transport problem that transports $N$ ``masses'' of weight 1 at each of the tiles to two bins of ``mass'' $k$ and $N-k$, respectively representing selected and non-selected tiles. We specify that the utility of assigning tile $i$ to the selected or unselected bin is $s_i$ or $0$ respectively. The solution is a transport plan parameterized by soft selection indicators $w_i \in [0, 1]$, $\sum_{i} w_i = k$, that give the proportion of tile $i$'s mass assigned to the selected bin, while the remainder, $1 - w_i$, is assigned to the unselected bin.
%Thus, $w_i$ serves as a ``soft'' selection indicator for tile $i$. 
SOFT uses the Sinkhorn method \cite{cuturi2013sinkhorn} to find this optimal transport plan in a differentiable way.

Alone, SOFT gives a relaxed, differentiable approximation to top-$k$ selection suitable for training a neural network, but it does not allow for sampling. To regularize training, we add sampling with the Gumbel-Sinkhorn method of \citet{mena2018learning}. It finds adjusted logits, $\tilde{s}_i$, before selection by scaling by a temperature $T$ (0.5 in our experiments) and adding standard i.i.d.\ Gumbel noise $G_i$, i.e.\ $\tilde{s}_i = s_i / T + G_i$, thereby sampling tiles without replacement with a probability of $\mathrm{softmax}(s_i / T)$ in a differentiable way~\cite{kool2019stochastic}.

The Sinkhorn method is usually an iterative process, but with two bins it simplifies to finding the value of a single Lagrange multiplier, $\mu$, that when known gives an efficient closed form solution for $w_i$ as $w_i = \sigma\big((\tilde{s}_i + \mu) / \tau\big)$, where $\sigma$ is the logistic function and $\tau$ the entropic regularization parameter (see \appendixref{sec:supp_relaxation} for the proof and further explanation). Therefore, with $\tilde{s}_i$ known, we substitute this expression into the constraint $\sum_{i} w_i = k$ and solve the constraint for $\mu$ using interval bisection, detached from the auto-differentiation computational graph, before applying the expression again with known $\mu$ and auto-differentiation enabled to find $w_i$ and continue the forward pass.
During training, $\tau$ is annealed geometrically from $0.3$ towards $0.03$ at epoch 25 to reduce the strength of the entropic regularization.
At inference, we replace this process with selection of the top-$k$ tiles according to $\tilde{s}_i$ (or $s_i$ for a deterministic selection) and set these $w_i$ to 1 and the rest to 0.
%At inference, the $k$ tiles are drawn without replacement with probability proportional to $\mathrm{softmax}(s / T)$. Following~\cite{kool2019stochastic}, the $k$ tiles with the largest scores are selected after temperature scaling and addition of standard i.i.d. Gumbel noise ($G_i$) to give modified scores:
%where $T = 0.5$ is a sampling temperature.
%We write $m \in \{0, 1\}^N$ for the indicator of the drawn set, giving $\sum_i m_i = k$.

%During training, the sampling process is relaxed so that the classification loss backpropagates to the tile selector network.
%Following Xie \etal~\cite{xie2020topk}, we pose the selection of $k$ of $N$ tiles as the entropic optimal-transport problem between the $N$ tiles and two bins of mass $k$ and $N - k$.
%The binary indicators, $m_i$ are replaced by $w_i \in [0, 1]$ where $\sum_i w_i = k$.
%With every tile assigned in full, the Sinkhorn fixed point~\cite{cuturi2013sinkhorn} collapses to one dual variable $\mu$ and the relaxed membership is
%$\mu$ is found by bisection; its dependence on $s$ enters the gradient through one Newton step on the constraint, the implicit-function derivative at the root (\appendixref{sec:supp_relaxation}).
%As $\tau \to 0$, $w \to m$.
%$\tau$ is annealed geometrically from $0.3$ towards $0.03$ at epoch 25; with early stopping, the kept checkpoints have $\tau$ between $0.05$ and $0.3$.
%Validation and inference use the hard draw $m$.

\paragraph{Selection-weighted classifier head.}
To create a classifier head using the ``soft'' selected tiles from the previous step, we adapt ABMIL~\cite{ilse2018attention} by incorporating $w_i$ as weighting terms. We first calculate an attention logit, $a_i$, for each tile based on its feature vector $\mathbf{f}_i$ (not considering the thumbnail-based selection) using the standard ABMIL gated attention head as $\mathbf{h}_i = \mathrm{ReLU}(\mathbf{P} \mathbf{f}_i)$ and $a_i = \mathbf{u}^{\top}\big(\tanh(\mathbf{Q} \mathbf{h}_i) \odot \sigma(\mathbf{R} \mathbf{h}_i)\big)$, where $\mathbf{P} \in \mathbb{R}^{512 \times d}$, $\mathbf{Q} \in \mathbb{R}^{256 \times 512}$, $\mathbf{R} \in \mathbb{R}^{256 \times 512}$, and $\mathbf{u} \in \mathbb{R}^{256}$ are learned and $\odot$ is elementwise multiplication.

The selection indicators are then incorporated into the softmax that assigns a final attention weight to each tile, $\alpha_i = w_i \exp(a_i) / \sum_{j=1}^{N} w_j \exp(a_j)$, so that tiles with high $w_i$ weigh more in the classifier. Finally, tile feature vectors are aggregated by these weights to give a slide-level feature vector $\mathbf{z} = \sum_i \alpha_i \mathbf{h}_i$, $\mathbf{z} \in \mathbb{R}^{512}$, before a final fully-connected layer maps $\mathbf{z}$ to the classification $\hat{y}$.
At inference, using binary values of $w_i$ in $\alpha_i$ recovers the standard softmax over the selected tiles, while unselected tiles are given no weight ($w_i = 0 \Rightarrow \alpha_i = 0$) so their feature vectors $\mathbf{f}_i$ and attention logits $a_i$ need not be calculated.

\paragraph{Attention-selection alignment loss.}
The performance of the selection-weighted classifier head can suffer if the selection logits $s_i$ calculated from the thumbnail are not well aligned with the classifier's attention logits $a_i$ calculated from the high-resolution tile.
To address this, we introduce an alignment loss term that distills the classifier's attention logits into the tile selector model's selection logits during training. Specifically, we apply the cross-entropy loss between the softmax of the two sets of logits, $\mathcal{L}_{\mathrm{align}} = -\sum_i \mathrm{softmax}(a)_i \, \log \mathrm{softmax}(s)_i$.
We backpropagate this loss only to the tile selection network and not the attention calculation by using a copy of the attention logits detached from the computational graph.

%On the whole-bag branch the attention $a^{\mathrm{full}}$ is the classifier's own ranking of the tiles, computed with every tile encoded.
%The alignment term trains the distribution of the scores towards it,
%\begin{equation}
%  \mathcal{L}_{\mathrm{align}} = -\sum_i \mathrm{softmax}(a^{\mathrm{full}})_i \, \log \mathrm{softmax}(s)_i,
%  \label{eq:align}
%\end{equation}
%with $a^{\mathrm{full}}$ detached, so that it equals $\mathrm{KL}(\mathrm{softmax}(a^{\mathrm{full}}) \,\|\, \mathrm{softmax}(s))$ up to a constant; it has the form of the listwise ranking loss of ListNet~\cite{cao2007listnet}.
%The attention is a free by-product of the whole-bag branch: no extra forward pass computes it.
%The total loss is

\paragraph{Multi-budget training.}
\label{sec:training}
We train with multiple budgets to obtain a single model with good classification performance across a range of budgets. Within each training iteration, we run the tile selection process three times with different budgets $k$ (\figureref{fig:method}) to give three different sets of tile selections, $w_{i,b}$, and classifications $\hat{y}_b$, then we average the classification losses for each. Inspired by the ``sandwich rule'' in slimmable networks~\cite{yu2019slimmable}, we always include a fixed minimum budget $k=k_{\min}$ and a full-bag budget $k=N$, and randomly select the third budget $\tilde{k}$ log-uniformly from the range $[k_{\min}, k_{\max}]$. In our experiments, we use $k_{\min}=4$, $k_{\max}=64$. Each branch samples its own Gumbel noise.
%Following the sandwich rule of universally slimmable networks~\cite{yu2019slimmable}, every training slide passes through three branches (\figureref{fig:method}): $k_{\min} = 4$ tiles, a budget $k$ drawn log-uniformly on $[k_{\min}, k_{\max}] = [4, 64]$, and the whole bag, the full bag inside Ixtli, where $w_i = 1$ for every tile.
The total loss is then given by $\mathcal{L} = \tfrac{1}{3} \sum_{b \in \{4,\, \tilde{k},\, N\}} \mathrm{CE}(\hat{y}_b, y) + \lambda \, \mathcal{L}_{\mathrm{align}}$, with $\lambda = 1$.

%The tile features come from CONCH v1.5~\cite{ding2025titan} in the main experiments, with $d = 768$.
%The classifier, the head, is attention-based MIL with gated attention~\cite{ilse2018attention} at the layer sizes of CLAM~\cite{lu2021clam}, trained from random weights and without the instance loss:  projects the feature to 512 dimensions, and
%is the attention logit of tile $i$, with hidden width 256.
%The selection enters the attention as a weight,
%\begin{equation}
%  \alpha_i = \frac{w_i \exp(a_i)}{\sum_j w_j \exp(a_j)},
%  \label{eq:attention}
%\end{equation}
%and the slide vector $z = \sum_i \alpha_i h_i$ gives the prediction ${\hat{y} = \mathrm{softmax}(W_c z)}$, as in attention-based MIL~\cite{ilse2018attention}.
%With the hard draw $w = m$, \equationref{eq:attention} is the softmax of the attention over the $k$ selected tiles alone, and the tiles with $m_i = 0$ never need to be encoded.
%With the relaxed $w$, every tile contributes in proportion to its membership and the gradient of the loss with respect to $w$, hence to $s$ and to the U-Net, is the gradient of an ordinary weighted average.

%\subsection{Training}
%\label{sec:training}
%\paragraph{Three budgets per slide.}
%\paragraph{Alignment.}

\paragraph{Optimization.}
We optimize $\mathcal{L}$ using Adam~\cite{kingma2015adam} for at most 25 epochs with learning rate $10^{-4}$, weight decay $10^{-5}$, and batch size one slide.
We monitor the validation classification loss, calculated with a fixed budget of $k=64$ and ``hard'' top-$k$ sampling (inference mode), and stop training after six epochs without improvement.
%Validation classifies every slide from one hard draw of 64 tiles, the largest training budget; the checkpoint with the lowest validation loss is kept and training stops after six epochs without improvement.

%: at $k = 256$ on TCGA-BRCA, where a slide has 14{,}784 tiles on average, 1.7\% of the full bag's encoder passes.
%Tissue segmentation and tiling precede every method alike and are timed apart (\tableref{tab:segmentation}).

\section{Experiments}
\label{sec:experiments}

\label{sec:setup}
\paragraph{Datasets and tasks.}
We evaluated Ixtli on six datasets covering four tasks that span diagnostic and therapeutic problems and vary in difficulty (\tableref{tab:cohorts}).  Two datasets address estrogen receptor (ER) status prediction from breast cancer H\&E slides. ER status guides use of endocrine therapy but is not routinely assessed from H\&E slides. TCGA-BRCA ER~\cite{tcga2012brca} contains 1{,}049 H\&E slides from 990 patients. Haiti ER, a private dataset, contains 2{,}782 slides from 1{,}232 patients treated at Zanmi Lasante (Haiti), and differs from TCGA-BRCA in patient demographics, tissue processing, and slide scanner~\cite{pulido2025espwa}.  This dataset was used under Mass General Brigham IRB 2023P002945. ER labels in both datasets were derived from immunohistochemistry.  Two datasets addressed histologic subtyping. UBC-OCEAN~\cite{farahani2022ovarian,asadi2024ocean} contains 497 WSIs of five ovarian carcinoma subtypes, and TCGA-RCC contains 936 WSIs of three renal cell carcinoma subtypes. PANCAN, a dataset available to academic researchers upon request, contains 340 pancreatic ductal adenocarcinoma H\&E slides from 181 patients, labeled as either classical or basal-like subtypes using RNA-based PurIST~\cite{rashid2020purist}.  Finally, CAMELYON17~\cite{bandi2019camelyon17,litjens2018camelyon} evaluated metastasis detection, and consists of 499 lymph node H\&E slides labeled as negative or positive for metastatic breast cancer. Positive slides are also graded by the size of their largest lesion, which allows study of metastases too small to see on the thumbnail. Each dataset was split into ten folds, grouped by patient and stratified by label. All methods used the same folds.

\paragraph{Training and evaluation.}
All methods used the same tiles, $256 \times 256$ pixels at $20\times$, and the same encoder, CONCH v1.5~\cite{ding2025titan}.  We trained one model per configuration and fold and selected the checkpoint on its validation partition.  Methods that sampled tiles, including Ixtli and ATS, classified each test WSI 30 times per budget, and AUROC was averaged over these samples.  We report the mean and standard deviation of AUROC over ten folds, averaged over classes for the multi-class tasks.

\paragraph{Baselines and competitors.}
The primary baseline was ABMIL trained on the full bag of tiles.  This used the same classifier head as Ixtli, so the difference between the two isolates the effect of tile selection.
We first applied three untrained tile selection rules to this model at inference: random sampling of tiles, a regular spatial grid, and the $k$ tiles with the highest hematoxylin density on the thumbnail~\cite{ruifrok2001quantification,macenko2009method}.
An ``oracle attention top-$k$'', passed only the $k$ tiles with the highest full-bag attention to the classifier. The oracle still required encoding every tile, but estimated performance if the selector could perfectly predict which tiles the full-bag model attends to.  Lastly, we trained a ResNet-34 using the slide thumbnail alone.

We also compared Ixtli with the six efficient methods described in \sectionref{sec:related}. We used released code for each method, except ADMIL, which we implemented from its paper (\appendixref{sec:supp_baselines}). Finally, we compared to seven additional full-bag aggregators (CLAM-SB, CLAM-MB, DSMIL, ACMIL, TransMIL, DTFD-MIL and MambaMIL~\cite{yang2024mambamil}).

%which choose their tiles starting from every $5\times$ tile (ZoomMIL), from $1.25\times$ tiles (HDMIL), from every $20\times$ tile (ADMIL and EAGLE) or from the thumbnail (ATS), or classify the slide from every $10\times$ tile (LRMIL).

\paragraph{Accuracy and compute relative to the full bag.}
\label{sec:results}
\begin{figure}[t]
  \centering
  \figpdf[0.9\textwidth]{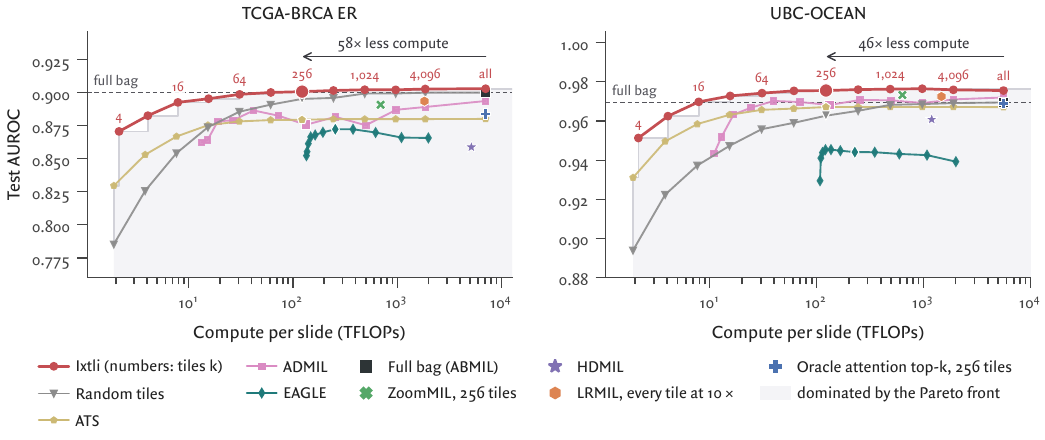}
  \caption{\textbf{Test AUROC against inference compute per slide}, mean over ten folds, for TCGA-BRCA ER and UBC-OCEAN.
  Each point plotted is one tile budget, doubling from 4 to 4{,}096 tiles, then all tiles.
  The numbers show the tile budgets, $k$ for Ixtli, with $k=256$ emphasized.
  \figureref{fig:pareto_others} shows the other datasets.}
  \label{fig:pareto}
\end{figure}
\begin{table}[t]
  \centering
  \setlength{\tabcolsep}{4.0pt}
  \caption{\textbf{Test AUROC on the six datasets}, mean over ten folds (standard deviations in \tableref{tab:main_sd}), and, per TCGA-BRCA ER slide, the megabytes read and the TFLOPs of the encoder and of the selection and aggregation networks (thumbnail or low-resolution network, tile selector and aggregator).
  \textit{Efficient methods} and \textit{Baselines} are computed using 256 tiles if the method allows for choosing a budget.
  Bold: the highest AUROC of the efficient methods and of the full-bag models.}
  \label{tab:main}
  \small\begin{tabular}{@{}c@{\hspace{3pt}}lc@{\hspace{3.25\tabcolsep}}c@{\hspace{0.75\tabcolsep}}ccccccc@{}}
\toprule
 &  & \begin{tabular}[b]{@{}c@{}}Data\\read\end{tabular} & Enc. & \begin{tabular}[b]{@{}c@{}}Select.\\+\,aggr.\end{tabular} & \multicolumn{6}{c}{AUROC} \\
\cmidrule(l){6-11}
 & Method & MB & \multicolumn{2}{c}{TFLOPs} & BRCA & Haiti & OCEAN & Pancan & RCC & CAM17 \\
\midrule
 & Ixtli (ours) & 27.5 & 122 & 0.236 & \textbf{0.901} & \textbf{0.803} & \textbf{0.976} & \textbf{0.746} & 0.989 & 0.899 \\
 & ZoomMIL & 143 & 695 & 0.005 & 0.891 & 0.780 & 0.973 & 0.726 & \textbf{0.994} & \textbf{0.946} \\
 & LRMIL & 142 & 1,828 & 0.005 & 0.894 & 0.798 & 0.973 & 0.741 & 0.990 & 0.911 \\
\smash{{\rotatebox[origin=c]{90}{\textit{Efficient methods}}}} & ADMIL & 751 & 122 & 11.4 & 0.876 & 0.802 & 0.968 & 0.730 & 0.989 & 0.922 \\
 & HDMIL & 612 & 5,154 & 0.018 & 0.859 & 0.742 & 0.961 & 0.681 & 0.989 & 0.945 \\
 & EAGLE & 751 & 122 & 133 & 0.872 & 0.790 & 0.944 & 0.732 & 0.979 & 0.841 \\
 & ATS & 27.5 & 122 & 0.002 & 0.880 & 0.776 & 0.967 & 0.704 & 0.983 & 0.801 \\
\midrule
 & Oracle top-$k$ & 751 & 7,064 & 0.020 & 0.884 & 0.798 & 0.969 & 0.737 & 0.984 & 0.959 \\
 & Regular grid & 23.0 & 122 & $<$0.001 & 0.894 & 0.789 & 0.963 & 0.735 & 0.987 & 0.853 \\
\smash{{\rotatebox[origin=c]{90}{\textit{Baselines}}}} & Random tiles & 23.0 & 122 & $<$0.001 & 0.895 & 0.789 & 0.963 & 0.737 & 0.987 & 0.844 \\
 & Hematoxylin & 27.5 & 122 & $<$0.001 & 0.869 & 0.781 & 0.949 & 0.744 & 0.958 & 0.631 \\
 & Thumbnail & 4.59 & -- & 0.153 & 0.646 & 0.562 & 0.876 & 0.612 & 0.956 & 0.649 \\
\midrule
 & ABMIL & 751 & 7,064 & 0.019 & \textbf{0.900} & 0.797 & 0.969 & 0.736 & 0.988 & \textbf{0.963} \\
 & DTFD-MIL & 751 & 7,064 & 0.016 & 0.896 & \textbf{0.805} & 0.976 & 0.723 & 0.989 & 0.961 \\
 & ACMIL & 751 & 7,064 & 0.016 & 0.894 & 0.805 & \textbf{0.977} & 0.730 & \textbf{0.991} & 0.953 \\
\smash{\raisebox{-0.5\normalbaselineskip}{\rotatebox[origin=c]{90}{\textit{Full-bag models}}}} & CLAM-SB & 751 & 7,064 & 0.019 & 0.899 & 0.791 & 0.973 & 0.735 & 0.990 & 0.958 \\
 & CLAM-MB & 751 & 7,064 & 0.019 & 0.899 & 0.796 & 0.973 & 0.731 & 0.990 & 0.945 \\
 & DSMIL & 751 & 7,064 & 0.004 & 0.889 & 0.794 & 0.965 & 0.739 & 0.988 & 0.958 \\
 & MambaMIL & 751 & 7,064 & 0.128 & 0.889 & 0.786 & 0.970 & \textbf{0.754} & 0.989 & 0.922 \\
 & TransMIL & 751 & 7,064 & 0.088 & 0.876 & 0.795 & 0.969 & 0.727 & 0.989 & 0.940 \\
\bottomrule
\end{tabular}

\end{table}

On five of six datasets, Ixtli matched the AUROC of full-bag ABMIL while encoding only 256 tiles per WSI (\tableref{tab:main}).
These were TCGA-BRCA ER (0.901 vs.\ 0.900), Haiti ER (0.803 vs.\ 0.797), UBC-OCEAN (0.976 vs.\ 0.969), Pancan (0.746 vs.\ 0.736) and TCGA-RCC (0.989 vs.\ 0.988).
Ixtli maintained the AUROC of the full bag on all five datasets, with no statistically significant loss in a paired bootstrap over patients (\appendixref{sec:supp_tests}).
For these tasks, Ixtli was within 0.008 AUROC of the best of the eight full-bag models.
We chose 256 tiles as a conservative budget shared by all tasks.  On these five datasets, Ixtli's mean AUROC reached the full bag's with 16 to 128 tiles (\tableref{tab:smallest_k}).
At 256 tiles, Ixtli encoded 1.7\% of an average TCGA-BRCA WSI and used 58 times less compute than the full bag (\figureref{fig:pareto}).
The reduction was 37- to 58-fold on every dataset but Pancan, whose WSIs average 553 tiles (2.3-fold; \figureref{fig:pareto_others}).
On CAMELYON17, Ixtli fell short of the full bag (0.899 vs.\ 0.963), see further discussion below. The Virchow2~\cite{zimmermann2024virchow2} and H-optimus-0~\cite{saillard2024hoptimus} encoders gave similar results (\tableref{tab:encoders}).

\begin{figure}[t]
  \centering
  \figpdf[0.9\textwidth]{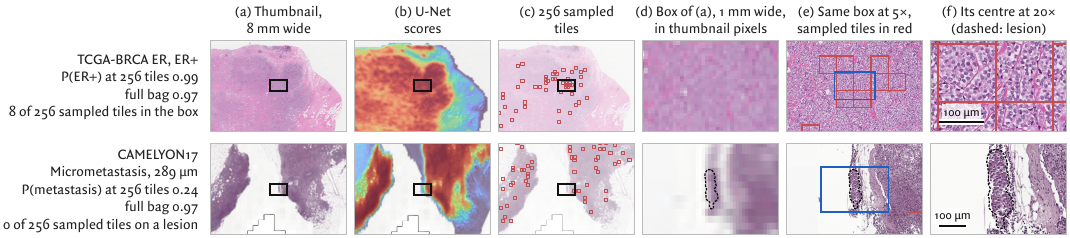}
  \caption{\textbf{Score maps and sampled tiles on two test slides}: the TCGA-BRCA ER slide from \figureref{fig:method} and a CAMELYON17 slide with a 0.3 mm micrometastasis that Ixtli missed.
  In the 1 mm box in the thumbnail (d), the lesion (dashed) spans about 4 by 6 pixels.
  Red: higher scores (b) and sampled tiles (c, e, f).}
  \label{fig:lesions}
\end{figure}
At 256 tiles, random tiles given to the full-bag model came close to Ixtli (0.895 vs.\ 0.901 on TCGA-BRCA ER and 0.789 vs.\ 0.803 on Haiti ER).
The advantage of the trained selector grew at lower tile budgets (\figureref{fig:pareto,fig:pareto_others}).
At 4 tiles, random tiles reached AUROCs of 0.785 and 0.681 on these two datasets, whereas Ixtli reached 0.871 and 0.759.
Ixtli outperformed two other thumbnail-based tile selectors: tiles of highest hematoxylin density (0.869 and 0.781 at 256 tiles) and ATS (0.880 and 0.776 at 256 tiles, 0.830 and 0.714 at 4).
The oracle attention top-$k$ of the full-bag model was below Ixtli at 256 tiles on the same five datasets.  We attribute this to the tendency of attention MIL methods to overfit~\cite{zhang2025aem}, whereas thumbnail-based selection may act as a regularizer.

\begin{figure}[t]
  \centering
  \figpdf[0.9\textwidth]{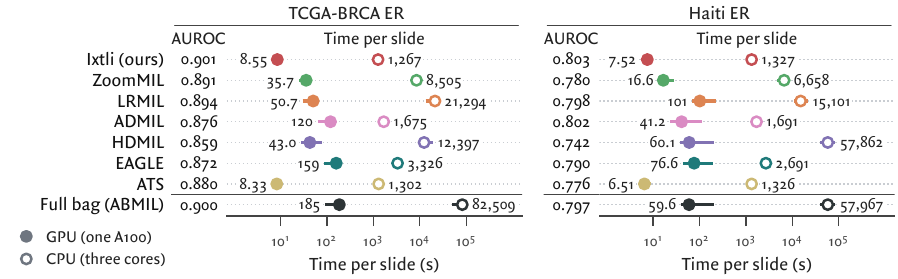}
  \caption{\textbf{Inference time per slide}: median wall-clock seconds from the slide file to the prediction, on one A100 GPU (30 test slides per dataset) and on three CPU cores (5 slides; \appendixref{sec:supp_cost}), at 256 tiles where the method takes a budget, with the test AUROC of \tableref{tab:main}.
  Bars span the first to the third quartile over the slides.}
  \label{fig:time}
\end{figure}
\paragraph{Comparison with other efficient methods.}
\label{sec:cost}

%Three of them, ZoomMIL, HDMIL and ADMIL, process every tile at some magnification before choosing, and LRMIL classifies the slide from every tile at $10\times$ without choosing any.
%Ixtli avoids this step, and its U-Net on the thumbnail accounts for 0.2\% of its FLOPs.
%Processing every tile does not give these methods a higher AUROC on four of the six datasets, where
On four of the six datasets, Ixtli had a higher AUROC than the six other efficient methods at the same or lower compute (\tableref{tab:main}, \figureref{fig:pareto,fig:time}).
On TCGA-BRCA ER, LRMIL and ZoomMIL came closest (0.894 and 0.891 vs.\ 0.901 for Ixtli), but required 1{,}828 and 695 TFLOPs per slide against Ixtli's 123, since LRMIL encodes every tile at $10\times$ and ZoomMIL every tile at $5\times$ before it zooms in.
HDMIL still encoded 73\% of the tiles.
ADMIL encoded as few tiles as Ixtli, but reading every $20\times$ tile to select them took most of its 120\,s per slide on the GPU.
EAGLE also encoded 256 tiles, but running CTransPath~\cite{wang2022ctranspath} on every $20\times$ tile brought it to 255 TFLOPs and 159\,s per slide on the GPU. On Haiti ER, ADMIL was the closest (0.802 vs.\ 0.803), and it took 41\,s per slide on the GPU against 7.5\,s for Ixtli.
ATS had very similar computational cost to Ixtli, but lower performance.  The two exceptions were TCGA-RCC, where ZoomMIL reached 0.994 AUROC and Ixtli 0.989 (\tableref{tab:tests_rest}), and CAMELYON17 (below).

FLOPs do not capture the time taken to read the tiles, so we also timed each method from opening the slide file to the prediction (\figureref{fig:time}).
On one GPU, a TCGA-BRCA slide took 185\,s with the full bag and 8.5\,s with Ixtli.
Most of Ixtli's GPU time went to reading 256 scattered tiles from the file, keeping the wall-clock speed-up below the FLOP ratio.
On three CPU cores, classification took 23 hours with the full bag and 21 minutes with Ixtli, 65 times less.
These times reflect our hardware (\appendixref{sec:supp_cost}) and will vary in other setups.

\begin{table}[t]
  \centering
  \setlength{\tabcolsep}{2.5pt}
  \caption{\textbf{Ablation of Ixtli's components on TCGA-BRCA ER}, test AUROC at 256, 16 and 4 tiles, mean over ten folds.
  One budget: a single budget sampled on $[4, 64]$ is trained instead of the multi-budget training; noise: the Gumbel noise of the sampling.
  *: paired Wilcoxon $p < 0.05$ against Ixtli over the folds.}
  \label{tab:ablation_components}
  \footnotesize\begin{tabular}{@{}lccc@{\hspace{9pt}}lccc@{}}
\toprule
Variant & 256 & 16 & 4 & Variant & 256 & 16 & 4 \\
\midrule
\textbf{Ixtli} & \textbf{0.901} & \textbf{0.893} & \textbf{0.871} & One budget & 0.892 & 0.882 & 0.858 \\
No trained selector & 0.890 & 0.864* & 0.810* & One budget, no alignment & 0.896 & 0.882* & 0.848* \\
No Gumbel noise & 0.894 & 0.868* & 0.840* & Noise in training only & 0.897 & 0.881* & 0.858 \\
No alignment loss & 0.894* & 0.881* & 0.846* & Noise at test only & 0.894 & 0.879 & 0.854* \\
Post hoc selector & 0.891 & 0.859* & 0.841 & & & & \\
\bottomrule
\end{tabular}

\end{table}
\paragraph{Ablation study.}
\label{sec:ablations}

Every component of Ixtli contributed to its accuracy (\tableref{tab:ablation_components}).
We retrained Ixtli on TCGA-BRCA ER without the trained selector, the Gumbel noise, the multi-budget training or the alignment loss, and each removal lowered the AUROC at 256, 16 and 4 tiles.
The differences grew as the budget shrank.
At 16 tiles, removing the trained selector, the Gumbel noise or the alignment loss lowered the AUROC from 0.893 to 0.864, 0.868 and 0.881, each of which was statistically significant.
At 4 tiles, the same three removals lowered it, again significantly, from 0.871 to 0.810, 0.840 and 0.846.
Without the multi-budget training, the alignment loss helped only at 4 tiles.
\tableref{tab:ablation} varies the temperature, the thumbnail resolution, the largest training budget and the aggregator.

\paragraph{Thumbnail resolution limits detection of small metastases.}
\label{sec:camelyon}
Unlike other datasets, the correct classification in CAMELYON17 can depend on lesions only a few cells in size, whereas a single tile is fewer than three thumbnail pixels wide (\figureref{fig:lesions}).
The full bag achieved an AUROC of 0.963 AUROC, compared with 0.899 for Ixtli (at 256 tiles) and 0.844 for random tiles (\tableref{tab:main}).
When the same classifier received the 256 tiles identified by oracle attention (calculated by encoding all tiles), AUROC was 0.950.  This result suggests that the deficit arose from tile selection and not from the classifier.
Performance also varied by metastasis size. Ixtli matched the full bag on macrometastases (0.998 against 0.999 AUROC), but not on micrometastases (0.901 against 0.985) and isolated tumor cells (0.652 against 0.865) (\figureref{fig:camelyon}).
Doubling the thumbnail resolution to 2048 px resulted in similar AUROC (\appendixref{sec:supp_camelyon}).
Four of the five competing methods that select tiles at higher magnification ($1.25\times$ to $20\times$) performed better here (e.g., 0.946 for ZoomMIL). Thumbnail-based selection is therefore unsuitable for tasks that depend on very small regions.

\paragraph{Limitations.}
Beyond the thumbnail resolution discussed above, training still requires encoding every tile, so Ixtli reduces the cost of inference but not of training.
Ixtli's prediction also depends on which tiles are sampled. At 256 tiles, the predicted class changed in at least one of 30 samples for 5\% of the TCGA-BRCA ER slides and 9\% of the Haiti ER slides (\appendixref{sec:supp_draws}). In future work, a second selection at an intermediate magnification, inside the regions with the highest scores, could extend Ixtli to tasks involving structures that cannot be seen on the thumbnail.

%Haiti ER and Pancan are private, shared on request under the conditions of \appendixref{sec:supp_cohorts}, so their results cannot be reproduced publicly.

\section{Conclusion}
\label{sec:conclusion}

The computational cost of encoding every tile within a WSI hinders the deployment of WSI classification models in settings without high-end GPUs. Ixtli addresses this bottleneck by learning to select high-resolution tiles from a single pass over the slide thumbnail.  The tile selector and classifier are trained jointly, so the classification objective guides which tiles are selected for each task.  Using 256 tiles (about 1.7\% of an average WSI), Ixtli achieved AUROC comparable to full-bag ABMIL on five of six datasets spanning diagnostic and therapeutically relevant tasks.  Performance was lower on CAMELYON17, where detection of micrometastases cannot be easily identified from the thumbnail. Collectively, this work suggests that thumbnail-guided tile selection is a practical solution to reduce inference cost and facilitate deployment of WSI classification models in resource-limited settings.

%uilds upon and illustrates that thumbnail-guided selection may be a practical way to reduce the inference cost and deploy WSI classification models.   which trains a U-Net on the thumbnail to score every tile position, samples $k$ of them, and classifies the slide from those tiles alone. A relaxed top-$k$ selection lets us train the selector together with the classifier. Because many tiles of a slide are redundant for labels that depend on the pattern of the tissue, such as ER status and tumor subtype, 256 selected tiles are enough to reach the AUROC of the full bag on five of the six datasets. Running the selector once on the thumbnail, instead of invoking a selection model many times per slide at a higher magnification, also makes Ixtli cheaper than most competing methods. Since the encoder dominates the compute, Ixtli classifies a slide in about 20 minutes on three CPU cores, compared to 16 to 23 hours for the full bag model, so it can be deployed where high-end GPU clusters are out of reach. 

\midlacknowledgments{This work was supported by grant \mbox{HT9425-25-1-0890} from the US Department of Defense Congressionally Directed Medical Research Programs Breast Cancer Research Program and by NIH grant R01EB033773. AEK is supported by the NIH (K08EB037077) and the William G. Kaelin, Jr., M.D., Physician-Scientist Award of the Damon Runyon Cancer Research Foundation (\mbox{PST-36-21}). Much of the computation required for this research was performed on computational hardware generously provided by the Massachusetts Life Sciences Center (\url{https://www.masslifesciences.com/}).}

\clearpage  % references and appendices do not count toward the page limit
\bibliography{references}

\begin{thebibliography}{58}
\providecommand{\natexlab}[1]{#1}
\providecommand{\url}[1]{\texttt{#1}}
\expandafter\ifx\csname urlstyle\endcsname\relax
  \providecommand{\doi}[1]{doi: #1}\else
  \providecommand{\doi}{doi: \begingroup \urlstyle{rm}\Url}\fi

\bibitem[Amgad et~al.(2019)Amgad, Elfandy, Hussein, Atteya, Elsebaie, Elnasr,
  Sakr, Salem, Ismail, Saad, Ahmed, Elsebaie, Rahman, Ruhban, Elgazar, Alagha,
  Osman, Alhusseiny, Khalaf, Younes, Abdulkarim, Younes, Gadallah, Elkashash,
  Fala, Zaki, Beezley, Chittajallu, Manthey, Gutman, and Cooper]{amgad2019bcss}
Mohamed Amgad, Habiba Elfandy, Hagar Hussein, Lamees~A. Atteya, Mai A.~T.
  Elsebaie, Lamia S.~Abo Elnasr, Rokia~A. Sakr, Hazem S.~E. Salem, Ahmed~F.
  Ismail, Anas~M. Saad, Joumana Ahmed, Maha A.~T. Elsebaie, Mustafijur Rahman,
  Inas~A. Ruhban, Nada~M. Elgazar, Yahya Alagha, Mohamed~H. Osman, Ahmed~M.
  Alhusseiny, Mariam~M. Khalaf, Abo-Alela~F. Younes, Ali Abdulkarim, Duaa~M.
  Younes, Ahmed~M. Gadallah, Ahmad~M. Elkashash, Salma~Y. Fala, Basma~M. Zaki,
  Jonathan Beezley, Deepak~R. Chittajallu, David Manthey, David~A. Gutman, and
  Lee A.~D. Cooper.
\newblock Structured crowdsourcing enables convolutional segmentation of
  histology images.
\newblock \emph{Bioinformatics}, 35\penalty0 (18):\penalty0 3461--3467, 2019.
\newblock \doi{10.1093/bioinformatics/btz083}.

\bibitem[Asadi-Aghbolaghi et~al.(2024)Asadi-Aghbolaghi, Farahani, Zhang,
  Akbari, Kim, Chow, Dane, {OCEAN Challenge Consortium}, {OTTA Consortium},
  Huntsman, Gilks, Ramus, K{\"o}bel, Karnezis, and Bashashati]{asadi2024ocean}
Maryam Asadi-Aghbolaghi, Hossein Farahani, Allen Zhang, Ardalan Akbari, Sirim
  Kim, Ashley Chow, Sohier Dane, {OCEAN Challenge Consortium}, {OTTA
  Consortium}, David~G. Huntsman, C.~Blake Gilks, Susan Ramus, Martin
  K{\"o}bel, Anthony~N. Karnezis, and Ali Bashashati.
\newblock Machine learning-driven histotype diagnosis of ovarian carcinoma:
  Insights from the {OCEAN} {AI} challenge.
\newblock medRxiv preprint 2024.04.19.24306099, 2024.

\bibitem[Bandi et~al.(2019)Bandi, Geessink, Manson, Dijk, Balkenhol, Hermsen,
  {Ehteshami Bejnordi}, Lee, Paeng, Zhong, Li, Zanjani, Zinger, Fukuta, Komura,
  Ovtcharov, Cheng, Zeng, Thagaard, Dahl, Lin, Chen, Jacobsson, Hedlund, Cetin,
  Halici, Jackson, Chen, Both, Franke, Kusters-Vandevelde, Vreuls, Bult, van
  Ginneken, van~der Laak, and Litjens]{bandi2019camelyon17}
Peter Bandi, Oscar Geessink, Quirine Manson, Marcory~Van Dijk, Maschenka
  Balkenhol, Meyke Hermsen, Babak {Ehteshami Bejnordi}, Byungjae Lee, Kyunghyun
  Paeng, Aoxiao Zhong, Quanzheng Li, Farhad~Ghazvinian Zanjani, Svitlana
  Zinger, Keisuke Fukuta, Daisuke Komura, Vlado Ovtcharov, Shenghua Cheng,
  Shaoqun Zeng, Jeppe Thagaard, Anders~B. Dahl, Huangjing Lin, Hao Chen, Ludwig
  Jacobsson, Martin Hedlund, Melih Cetin, Eren Halici, Hunter Jackson, Richard
  Chen, Fabian Both, Jorg Franke, Heidi Kusters-Vandevelde, Willem Vreuls,
  Peter Bult, Bram van Ginneken, Jeroen van~der Laak, and Geert Litjens.
\newblock From detection of individual metastases to classification of lymph
  node status at the patient level: The {CAMELYON17} challenge.
\newblock \emph{IEEE Transactions on Medical Imaging}, 38\penalty0
  (2):\penalty0 550--560, 2019.
\newblock \doi{10.1109/TMI.2018.2867350}.

\bibitem[Campanella et~al.(2019)Campanella, Hanna, Geneslaw, Miraflor, Silva,
  Busam, Brogi, Reuter, Klimstra, and Fuchs]{campanella2019clinical}
Gabriele Campanella, Matthew~G. Hanna, Luke Geneslaw, Allen Miraflor, Vitor
  Werneck~Krauss Silva, Klaus~J. Busam, Edi Brogi, Victor~E. Reuter, David~S.
  Klimstra, and Thomas~J. Fuchs.
\newblock Clinical-grade computational pathology using weakly supervised deep
  learning on whole slide images.
\newblock \emph{Nature Medicine}, 25\penalty0 (8):\penalty0 1301--1309, 2019.
\newblock \doi{10.1038/s41591-019-0508-1}.

\bibitem[Chen et~al.(2024)Chen, Ding, Lu, Williamson, Jaume, Song, Chen, Zhang,
  Shao, Shaban, Williams, Oldenburg, Weishaupt, Wang, Vaidya, Le, Gerber,
  Sahai, Williams, and Mahmood]{chen2024uni}
Richard~J. Chen, Tong Ding, Ming~Y. Lu, Drew F.~K. Williamson, Guillaume Jaume,
  Andrew~H. Song, Bowen Chen, Andrew Zhang, Daniel Shao, Muhammad Shaban, Mane
  Williams, Lukas Oldenburg, Luca~L. Weishaupt, Judy~J. Wang, Anurag Vaidya,
  Long~Phi Le, Georg Gerber, Sharifa Sahai, Walt Williams, and Faisal Mahmood.
\newblock Towards a general-purpose foundation model for computational
  pathology.
\newblock \emph{Nature Medicine}, 30\penalty0 (3):\penalty0 850--862, 2024.
\newblock \doi{10.1038/s41591-024-02857-3}.

\bibitem[Cordonnier et~al.(2021)Cordonnier, Mahendran, Dosovitskiy,
  Weissenborn, Uszkoreit, and Unterthiner]{cordonnier2021patch}
Jean-Baptiste Cordonnier, Aravindh Mahendran, Alexey Dosovitskiy, Dirk
  Weissenborn, Jakob Uszkoreit, and Thomas Unterthiner.
\newblock Differentiable patch selection for image recognition.
\newblock In \emph{Proceedings of the IEEE/CVF Conference on Computer Vision
  and Pattern Recognition (CVPR)}, pages 2351--2360, 2021.
\newblock \doi{10.1109/CVPR46437.2021.00238}.

\bibitem[Cuturi(2013)]{cuturi2013sinkhorn}
Marco Cuturi.
\newblock {Sinkhorn} distances: Lightspeed computation of optimal transport.
\newblock In \emph{Advances in Neural Information Processing Systems
  (NeurIPS)}, volume~26, pages 2292--2300, 2013.

\bibitem[Deng et~al.(2009)Deng, Dong, Socher, Li, Li, and
  Fei-Fei]{deng2009imagenet}
Jia Deng, Wei Dong, Richard Socher, Li-Jia Li, Kai Li, and Li~Fei-Fei.
\newblock {ImageNet}: A large-scale hierarchical image database.
\newblock In \emph{Proceedings of the IEEE Conference on Computer Vision and
  Pattern Recognition (CVPR)}, pages 248--255, 2009.
\newblock \doi{10.1109/CVPR.2009.5206848}.

\bibitem[Ding et~al.(2025)Ding, Wagner, Song, Chen, Lu, Zhang, Vaidya, Jaume,
  Shaban, Kim, Williamson, Robertson, Chen, Almagro-P{\'e}rez, Doucet, Sahai,
  Chen, Chen, Komura, Kawabe, Ochi, Sato, Yokose, Miyagi, Ishikawa, Gerber,
  Peng, Le, and Mahmood]{ding2025titan}
Tong Ding, Sophia~J. Wagner, Andrew~H. Song, Richard~J. Chen, Ming~Y. Lu,
  Andrew Zhang, Anurag~J. Vaidya, Guillaume Jaume, Muhammad Shaban, Ahrong Kim,
  Drew F.~K. Williamson, Harry Robertson, Bowen Chen, Cristina
  Almagro-P{\'e}rez, Paul Doucet, Sharifa Sahai, Chengkuan Chen, Christina~S.
  Chen, Daisuke Komura, Akihiro Kawabe, Mieko Ochi, Shinya Sato, Tomoyuki
  Yokose, Yohei Miyagi, Shumpei Ishikawa, Georg Gerber, Tingying Peng, Long~Phi
  Le, and Faisal Mahmood.
\newblock A multimodal whole-slide foundation model for pathology.
\newblock \emph{Nature Medicine}, 31\penalty0 (11):\penalty0 3749--3761, 2025.
\newblock \doi{10.1038/s41591-025-03982-3}.

\bibitem[Dong et~al.(2025)Dong, Jiang, Jiang, Li, and Zhang]{dong2025hdmil}
Jiuyang Dong, Junjun Jiang, Kui Jiang, Jiahan Li, and Yongbing Zhang.
\newblock Fast and accurate gigapixel pathological image classification with
  hierarchical distillation multi-instance learning.
\newblock In \emph{Proceedings of the IEEE/CVF Conference on Computer Vision
  and Pattern Recognition (CVPR)}, pages 30818--30828, 2025.
\newblock \doi{10.1109/CVPR52734.2025.02870}.

\bibitem[Efron and Tibshirani(1993)]{efron1993bootstrap}
Bradley Efron and Robert~J. Tibshirani.
\newblock \emph{An Introduction to the Bootstrap}.
\newblock Chapman and Hall, 1993.
\newblock \doi{10.1007/978-1-4899-4541-9}.

\bibitem[Farahani et~al.(2022)Farahani, Boschman, Farnell, Darbandsari, Zhang,
  Ahmadvand, Jones, Huntsman, K{\"o}bel, Gilks, Singh, and
  Bashashati]{farahani2022ovarian}
Hossein Farahani, Jeffrey Boschman, David Farnell, Amirali Darbandsari, Allen
  Zhang, Pouya Ahmadvand, Steven J.~M. Jones, David Huntsman, Martin K{\"o}bel,
  C.~Blake Gilks, Naveena Singh, and Ali Bashashati.
\newblock Deep learning-based histotype diagnosis of ovarian carcinoma
  whole-slide pathology images.
\newblock \emph{Modern Pathology}, 35\penalty0 (12):\penalty0 1983--1990, 2022.
\newblock \doi{10.1038/s41379-022-01146-z}.

\bibitem[Goode et~al.(2013)Goode, Gilbert, Harkes, Jukic, and
  Satyanarayanan]{goode2013openslide}
Adam Goode, Benjamin Gilbert, Jan Harkes, Drazen Jukic, and Mahadev
  Satyanarayanan.
\newblock {OpenSlide}: A vendor-neutral software foundation for digital
  pathology.
\newblock \emph{Journal of Pathology Informatics}, 4\penalty0 (1):\penalty0 27,
  2013.
\newblock \doi{10.4103/2153-3539.119005}.

\bibitem[He et~al.(2016)He, Zhang, Ren, and Sun]{he2016resnet}
Kaiming He, Xiangyu Zhang, Shaoqing Ren, and Jian Sun.
\newblock Deep residual learning for image recognition.
\newblock In \emph{Proceedings of the IEEE Conference on Computer Vision and
  Pattern Recognition (CVPR)}, pages 770--778, 2016.
\newblock \doi{10.1109/CVPR.2016.90}.

\bibitem[Holm(1979)]{holm1979}
Sture Holm.
\newblock A simple sequentially rejective multiple test procedure.
\newblock \emph{Scandinavian Journal of Statistics}, 6\penalty0 (2):\penalty0
  65--70, 1979.

\bibitem[Ilse et~al.(2018)Ilse, Tomczak, and Welling]{ilse2018attention}
Maximilian Ilse, Jakub~M. Tomczak, and Max Welling.
\newblock Attention-based deep multiple instance learning.
\newblock In \emph{International Conference on Machine Learning (ICML)},
  volume~80 of \emph{Proceedings of Machine Learning Research}, pages
  2127--2136, 2018.

\bibitem[Jang et~al.(2017)Jang, Gu, and Poole]{jang2017gumbel}
Eric Jang, Shixiang Gu, and Ben Poole.
\newblock Categorical reparameterization with {Gumbel}-softmax.
\newblock In \emph{International Conference on Learning Representations
  (ICLR)}, 2017.

\bibitem[Katharopoulos and Fleuret(2019)]{katharopoulos2019ats}
Angelos Katharopoulos and Fran{\c{c}}ois Fleuret.
\newblock Processing megapixel images with deep attention-sampling models.
\newblock In \emph{International Conference on Machine Learning (ICML)},
  volume~97 of \emph{Proceedings of Machine Learning Research}, pages
  3282--3291, 2019.

\bibitem[Kingma and Ba(2015)]{kingma2015adam}
Diederik~P. Kingma and Jimmy Ba.
\newblock {Adam}: A method for stochastic optimization.
\newblock In \emph{International Conference on Learning Representations
  (ICLR)}, 2015.

\bibitem[Kool et~al.(2019)Kool, van Hoof, and Welling]{kool2019stochastic}
Wouter Kool, Herke van Hoof, and Max Welling.
\newblock Stochastic beams and where to find them: The {Gumbel}-top-$k$ trick
  for sampling sequences without replacement.
\newblock In \emph{International Conference on Machine Learning (ICML)},
  volume~97 of \emph{Proceedings of Machine Learning Research}, pages
  3499--3508, 2019.

\bibitem[Li et~al.(2021)Li, Li, and Eliceiri]{li2021dsmil}
Bin Li, Yin Li, and Kevin~W. Eliceiri.
\newblock Dual-stream multiple instance learning network for whole slide image
  classification with self-supervised contrastive learning.
\newblock In \emph{Proceedings of the IEEE/CVF Conference on Computer Vision
  and Pattern Recognition (CVPR)}, pages 14318--14328, 2021.
\newblock \doi{10.1109/CVPR46437.2021.01409}.

\bibitem[Litjens et~al.(2018)Litjens, Bandi, {Ehteshami Bejnordi}, Geessink,
  Balkenhol, Bult, Halilovic, Hermsen, van~de Loo, Vogels, Manson, Stathonikos,
  Baidoshvili, van Diest, Wauters, van Dijk, and van~der
  Laak]{litjens2018camelyon}
Geert Litjens, Peter Bandi, Babak {Ehteshami Bejnordi}, Oscar Geessink,
  Maschenka Balkenhol, Peter Bult, Altuna Halilovic, Meyke Hermsen, Rob van~de
  Loo, Rob Vogels, Quirine~F. Manson, Nikolas Stathonikos, Alexi Baidoshvili,
  Paul van Diest, Carla Wauters, Marcory van Dijk, and Jeroen van~der Laak.
\newblock 1399 {H\&E}-stained sentinel lymph node sections of breast cancer
  patients: The {CAMELYON} dataset.
\newblock \emph{GigaScience}, 7\penalty0 (6):\penalty0 giy065, 2018.
\newblock \doi{10.1093/gigascience/giy065}.

\bibitem[Lu et~al.(2021)Lu, Williamson, Chen, Chen, Barbieri, and
  Mahmood]{lu2021clam}
Ming~Y. Lu, Drew F.~K. Williamson, Tiffany~Y. Chen, Richard~J. Chen, Matteo
  Barbieri, and Faisal Mahmood.
\newblock Data-efficient and weakly supervised computational pathology on
  whole-slide images.
\newblock \emph{Nature Biomedical Engineering}, 5\penalty0 (6):\penalty0
  555--570, 2021.
\newblock \doi{10.1038/s41551-020-00682-w}.

\bibitem[Lu et~al.(2024)Lu, Chen, Williamson, Chen, Liang, Ding, Jaume,
  Odintsov, Le, Gerber, Parwani, Zhang, and Mahmood]{lu2024conch}
Ming~Y. Lu, Bowen Chen, Drew F.~K. Williamson, Richard~J. Chen, Ivy Liang, Tong
  Ding, Guillaume Jaume, Igor Odintsov, Long~Phi Le, Georg Gerber, Anil~V.
  Parwani, Andrew Zhang, and Faisal Mahmood.
\newblock A visual-language foundation model for computational pathology.
\newblock \emph{Nature Medicine}, 30\penalty0 (3):\penalty0 863--874, 2024.
\newblock \doi{10.1038/s41591-024-02856-4}.

\bibitem[Macenko et~al.(2009)Macenko, Niethammer, Marron, Borland, Woosley,
  Guan, Schmitt, and Thomas]{macenko2009method}
Marc Macenko, Marc Niethammer, J.~S. Marron, David Borland, John~T. Woosley,
  Xiaojun Guan, Charles Schmitt, and Nancy~E. Thomas.
\newblock A method for normalizing histology slides for quantitative analysis.
\newblock In \emph{IEEE International Symposium on Biomedical Imaging: From
  Nano to Macro (ISBI)}, pages 1107--1110, 2009.
\newblock \doi{10.1109/ISBI.2009.5193250}.

\bibitem[Maddison et~al.(2017)Maddison, Mnih, and Teh]{maddison2017concrete}
Chris~J. Maddison, Andriy Mnih, and Yee~Whye Teh.
\newblock The concrete distribution: A continuous relaxation of discrete random
  variables.
\newblock In \emph{International Conference on Learning Representations
  (ICLR)}, 2017.

\bibitem[Mena et~al.(2018)Mena, Belanger, Linderman, and
  Snoek]{mena2018learning}
Gonzalo Mena, David Belanger, Scott Linderman, and Jasper Snoek.
\newblock Learning latent permutations with gumbel-sinkhorn networks, 2018.
\newblock URL \url{https://arxiv.org/abs/1802.08665}.

\bibitem[Mollura et~al.(2020)Mollura, Culp, Pollack, Battino, Scheel, Mango,
  Elahi, Schweitzer, and Dako]{mollura2020ai}
Daniel~J. Mollura, Melissa~P. Culp, Erica Pollack, Gillian Battino, John~R.
  Scheel, Victoria~L. Mango, Ameena Elahi, Alan Schweitzer, and Farouk Dako.
\newblock Artificial intelligence in low- and middle-income countries:
  Innovating global health radiology.
\newblock \emph{Radiology}, 297\penalty0 (3):\penalty0 513--520, 2020.
\newblock \doi{10.1148/radiol.2020201434}.

\bibitem[Neidlinger et~al.(2026)Neidlinger, Lenz, Foersch, Loeffler, Clusmann,
  Gustav, Shaktah, Langer, Dislich, Boardman, French, Goode, Gsur, Brezina,
  Gunter, Steinfelder, Behrens, R{\"o}cken, Harrison, Peters, Phipps,
  Curigliano, Fusco, Marra, Hoffmeister, Brenner, and
  Kather]{neidlinger2026eagle}
Peter Neidlinger, Tim Lenz, Sebastian Foersch, Chiara M.~L. Loeffler, Jan
  Clusmann, Marco Gustav, Lawrence~A. Shaktah, Rupert Langer, Bastian Dislich,
  Lisa~A. Boardman, Amy~J. French, Ellen~L. Goode, Andrea Gsur, Stefanie
  Brezina, Marc~J. Gunter, Robert Steinfelder, Hans-Michael Behrens, Christoph
  R{\"o}cken, Tabitha Harrison, Ulrike Peters, Amanda~I. Phipps, Giuseppe
  Curigliano, Nicola Fusco, Antonio Marra, Michael Hoffmeister, Hermann
  Brenner, and Jakob~Nikolas Kather.
\newblock A deep learning framework for efficient pathology image analysis.
\newblock \emph{Nature Communications}, 17:\penalty0 5740, 2026.
\newblock \doi{10.1038/s41467-026-74918-9}.

\bibitem[Paszke et~al.(2019)Paszke, Gross, Massa, Lerer, Bradbury, Chanan,
  Killeen, Lin, Gimelshein, Antiga, Desmaison, K{\"o}pf, Yang, DeVito, Raison,
  Tejani, Chilamkurthy, Steiner, Fang, Bai, and Chintala]{paszke2019pytorch}
Adam Paszke, Sam Gross, Francisco Massa, Adam Lerer, James Bradbury, Gregory
  Chanan, Trevor Killeen, Zeming Lin, Natalia Gimelshein, Luca Antiga, Alban
  Desmaison, Andreas K{\"o}pf, Edward Yang, Zachary DeVito, Martin Raison,
  Alykhan Tejani, Sasank Chilamkurthy, Benoit Steiner, Lu~Fang, Junjie Bai, and
  Soumith Chintala.
\newblock {PyTorch}: An imperative style, high-performance deep learning
  library.
\newblock In \emph{Advances in Neural Information Processing Systems
  (NeurIPS)}, volume~32, pages 8026--8037, 2019.

\bibitem[Pulido-Arias et~al.(2025)Pulido-Arias, Henderson, Patel, Millien,
  Lormil, Jose, Flambert, Bontemps, Georges, Gunturi, Shah, Goncalves,
  Kalpathy-Cramer, Gerstner, Wander, Sirintrapun, Sgroi, Jeronimo, Castle,
  Landgraf, Brown, Fadelu, Shulman, Guttag, Milner, Brock, Bridge, and
  Kim]{pulido2025espwa}
Dagoberto Pulido-Arias, Rebecca Henderson, Milit Patel, Christophe Millien,
  Joarly Lormil, Marie~Djenane Jose, Gabriel Flambert, Jean Bontemps, Emmanuel
  Georges, Alekhya Gunturi, Palak Shah, Tiago Goncalves, Jayashree
  Kalpathy-Cramer, Elizabeth Gerstner, Seth~A. Wander, S.~Joe Sirintrapun,
  Dennis Sgroi, Jose Jeronimo, Philip~E. Castle, Kenneth Landgraf, Ali Brown,
  Temidayo Fadelu, Lawrence~N. Shulman, John Guttag, Dan Milner, Jane Brock,
  Christopher~P. Bridge, and Albert~E. Kim.
\newblock {ESPWA}: A deep learning tool to inform precision-based use of
  endocrine therapy in resource-limited settings.
\newblock bioRxiv preprint 2025.08.27.672012, 2025.

\bibitem[Pulido-Arias et~al.(2026)Pulido-Arias, Cleveland, Mindroc-Filimon,
  Kim, and Bridge]{pulidoarias2026thumbnail}
Dagoberto Pulido-Arias, Mason Cleveland, Diana Mindroc-Filimon, Albert Kim, and
  Christopher~P. Bridge.
\newblock Thumbnail-based tile selection for efficient whole-slide image
  classification in resource-limited pathology.
\newblock In \emph{Medical Image Computing and Computer-Assisted Intervention
  (MICCAI) Workshops, COMPAYL}, 2026.
\newblock URL \url{https://papers.miccai.org/miccai-2026-sat/COMPAYL_065.html}.

\bibitem[Qin et~al.(2024)Qin, Leichner, Delakis, Fornoni, Luo, Yang, Wang,
  Banbury, Ye, Akin, Aggarwal, Zhu, Moro, and Howard]{qin2024mobilenetv4}
Danfeng Qin, Chas Leichner, Manolis Delakis, Marco Fornoni, Shixin Luo, Fan
  Yang, Weijun Wang, Colby Banbury, Chengxi Ye, Berkin Akin, Vaibhav Aggarwal,
  Tenghui Zhu, Daniele Moro, and Andrew Howard.
\newblock {MobileNetV4}: Universal models for the mobile ecosystem.
\newblock In \emph{European Conference on Computer Vision (ECCV)}, pages
  78--96, 2024.
\newblock \doi{10.1007/978-3-031-73661-2_5}.

\bibitem[Rashid et~al.(2020)Rashid, Peng, Jin, Moffitt, Volmar, Belt, Panni,
  Nywening, Herrera, Moore, Hennessey, Morrison, Kawalerski, Nayyar, Chang,
  Schmidt, Kim, Linehan, and Yeh]{rashid2020purist}
Naim~U. Rashid, Xianlu~L. Peng, Chong Jin, Richard~A. Moffitt, Keith~E. Volmar,
  Brian~A. Belt, Roheena~Z. Panni, Timothy~M. Nywening, Silvia~G. Herrera,
  Kristin~J. Moore, Sarah~G. Hennessey, Ashley~B. Morrison, Ryan Kawalerski,
  Apoorve Nayyar, Audrey~E. Chang, Benjamin Schmidt, Hong~Jin Kim, David~C.
  Linehan, and Jen~Jen Yeh.
\newblock Purity independent subtyping of tumors ({PurIST}), a clinically
  robust, single-sample classifier for tumor subtyping in pancreatic cancer.
\newblock \emph{Clinical Cancer Research}, 26\penalty0 (1):\penalty0 82--92,
  2020.
\newblock \doi{10.1158/1078-0432.CCR-19-1467}.

\bibitem[Ronneberger et~al.(2015)Ronneberger, Fischer, and
  Brox]{ronneberger2015unet}
Olaf Ronneberger, Philipp Fischer, and Thomas Brox.
\newblock {U-Net}: Convolutional networks for biomedical image segmentation.
\newblock In \emph{Medical Image Computing and Computer-Assisted Intervention
  (MICCAI)}, pages 234--241, 2015.
\newblock \doi{10.1007/978-3-319-24574-4_28}.

\bibitem[Ruifrok and Johnston(2001)]{ruifrok2001quantification}
Arnout~C. Ruifrok and Dennis~A. Johnston.
\newblock Quantification of histochemical staining by color deconvolution.
\newblock \emph{Analytical and Quantitative Cytology and Histology},
  23\penalty0 (4):\penalty0 291--299, 2001.

\bibitem[Saillard et~al.(2024)Saillard, Jenatton, Llinares-L{\'o}pez, Mariet,
  Cahan{\'e}, Durand, and Vert]{saillard2024hoptimus}
Charlie Saillard, Rodolphe Jenatton, Felipe Llinares-L{\'o}pez, Zelda Mariet,
  David Cahan{\'e}, Eric Durand, and Jean-Philippe Vert.
\newblock {H-optimus-0}.
\newblock
  \url{https://github.com/bioptimus/releases/tree/main/models/h-optimus/v0},
  2024.

\bibitem[Shao et~al.(2021)Shao, Bian, Chen, Wang, Zhang, Ji, and
  Zhang]{shao2021transmil}
Zhuchen Shao, Hao Bian, Yang Chen, Yifeng Wang, Jian Zhang, Xiangyang Ji, and
  Yongbing Zhang.
\newblock {TransMIL}: Transformer based correlated multiple instance learning
  for whole slide image classification.
\newblock In \emph{Advances in Neural Information Processing Systems
  (NeurIPS)}, volume~34, pages 2136--2147, 2021.

\bibitem[Shin and Jeong(2026)]{shin2026lrmil}
Yonghan Shin and Won-Ki Jeong.
\newblock {LRMIL}: Efficient low-resolution multiple instance learning via
  high-resolution knowledge distillation for whole slide image classification.
\newblock In \emph{Medical Image Computing and Computer-Assisted Intervention
  (MICCAI)}, pages 289--298, 2026.
\newblock \doi{10.1007/978-3-032-38224-5_28}.

\bibitem[Stothers et~al.(2026)Stothers, Wu, and Lotter]{stothers2026admil}
Duncan Stothers, Ren-Chin Wu, and William Lotter.
\newblock {ADMIL}: Attention-distilled multiple instance learning for selective
  foundation model inference in pathology.
\newblock arXiv preprint arXiv:2608.22066, 2026.

\bibitem[Thandiackal et~al.(2022)Thandiackal, Chen, Pati, Jaume, Williamson,
  Gabrani, and Goksel]{thandiackal2022zoommil}
Kevin Thandiackal, Boqi Chen, Pushpak Pati, Guillaume Jaume, Drew F.~K.
  Williamson, Maria Gabrani, and Orcun Goksel.
\newblock Differentiable zooming for multiple instance learning on whole-slide
  images.
\newblock In \emph{European Conference on Computer Vision (ECCV)}, pages
  699--715, 2022.
\newblock \doi{10.1007/978-3-031-19803-8_41}.

\bibitem[{The Cancer Genome Atlas Network}(2012)]{tcga2012brca}
{The Cancer Genome Atlas Network}.
\newblock Comprehensive molecular portraits of human breast tumours.
\newblock \emph{Nature}, 490\penalty0 (7418):\penalty0 61--70, 2012.
\newblock \doi{10.1038/nature11412}.

\bibitem[{The Cancer Genome Atlas Research Network} et~al.(2013){The Cancer
  Genome Atlas Research Network}, Weinstein, Collisson, Mills, Shaw,
  Ozenberger, Ellrott, Shmulevich, Sander, and Stuart]{weinstein2013tcga}
{The Cancer Genome Atlas Research Network}, John~N. Weinstein, Eric~A.
  Collisson, Gordon~B. Mills, Kenna R.~Mills Shaw, Brad~A. Ozenberger, Kyle
  Ellrott, Ilya Shmulevich, Chris Sander, and Joshua~M. Stuart.
\newblock The {Cancer Genome Atlas} pan-cancer analysis project.
\newblock \emph{Nature Genetics}, 45\penalty0 (10):\penalty0 1113--1120, 2013.
\newblock \doi{10.1038/ng.2764}.

\bibitem[{Vafaei Sadr} et~al.(2024){Vafaei Sadr}, B{\"u}low, {von Stillfried},
  Schmitz, Pilva, H{\"o}lscher, Ha, Schweiker, and
  Boor]{vafaeisadr2024emissions}
Alireza {Vafaei Sadr}, Roman B{\"u}low, Saskia {von Stillfried}, Nikolas E.~J.
  Schmitz, Pourya Pilva, David~L. H{\"o}lscher, Peiman~Pilehchi Ha, Marcel
  Schweiker, and Peter Boor.
\newblock Operational greenhouse-gas emissions of deep learning in digital
  pathology: A modelling study.
\newblock \emph{The Lancet Digital Health}, 6\penalty0 (1):\penalty0 e58--e69,
  2024.
\newblock \doi{10.1016/S2589-7500(23)00219-4}.

\bibitem[Wang et~al.(2022)Wang, Yang, Zhang, Wang, Zhang, Yang, Huang, and
  Han]{wang2022ctranspath}
Xiyue Wang, Sen Yang, Jun Zhang, Minghui Wang, Jing Zhang, Wei Yang, Junzhou
  Huang, and Xiao Han.
\newblock Transformer-based unsupervised contrastive learning for
  histopathological image classification.
\newblock \emph{Medical Image Analysis}, 81:\penalty0 102559, 2022.
\newblock \doi{10.1016/j.media.2022.102559}.

\bibitem[Wang et~al.(2024)Wang, Zhao, Marostica, Yuan, Jin, Zhang, Li, Tang,
  Wang, Li, Wang, Peng, Zhu, Zhang, Jackson, Zhang, Dillon, Lin, Sholl, Denize,
  Meredith, Ligon, Signoretti, Ogino, Golden, Nasrallah, Han, Yang, and
  Yu]{wang2024chief}
Xiyue Wang, Junhan Zhao, Eliana Marostica, Wei Yuan, Jietian Jin, Jiayu Zhang,
  Ruijiang Li, Hongping Tang, Kanran Wang, Yu~Li, Fang Wang, Yulong Peng,
  Junyou Zhu, Jing Zhang, Christopher~R. Jackson, Jun Zhang, Deborah Dillon,
  Nancy~U. Lin, Lynette Sholl, Thomas Denize, David Meredith, Keith~L. Ligon,
  Sabina Signoretti, Shuji Ogino, Jeffrey~A. Golden, MacLean~P. Nasrallah, Xiao
  Han, Sen Yang, and Kun-Hsing Yu.
\newblock A pathology foundation model for cancer diagnosis and prognosis
  prediction.
\newblock \emph{Nature}, 634\penalty0 (8035):\penalty0 970--978, 2024.
\newblock \doi{10.1038/s41586-024-07894-z}.

\bibitem[Wilcoxon(1945)]{wilcoxon1945}
Frank Wilcoxon.
\newblock Individual comparisons by ranking methods.
\newblock \emph{Biometrics Bulletin}, 1\penalty0 (6):\penalty0 80--83, 1945.
\newblock \doi{10.2307/3001968}.

\bibitem[Xie and Ermon(2019)]{xie2019subset}
Sang~Michael Xie and Stefano Ermon.
\newblock Reparameterizable subset sampling via continuous relaxations.
\newblock In \emph{International Joint Conference on Artificial Intelligence
  (IJCAI)}, pages 3919--3925, 2019.
\newblock \doi{10.24963/ijcai.2019/544}.

\bibitem[Xie et~al.(2020)Xie, Dai, Chen, Dai, Zhao, Zha, Wei, and
  Pfister]{xie2020topk}
Yujia Xie, Hanjun Dai, Minshuo Chen, Bo~Dai, Tuo Zhao, Hongyuan Zha, Wei Wei,
  and Tomas Pfister.
\newblock Differentiable top-$k$ with optimal transport.
\newblock In \emph{Advances in Neural Information Processing Systems
  (NeurIPS)}, volume~33, pages 20520--20531, 2020.

\bibitem[Xiong et~al.(2021)Xiong, Zeng, Chakraborty, Tan, Fung, Li, and
  Singh]{xiong2021nystromformer}
Yunyang Xiong, Zhanpeng Zeng, Rudrasis Chakraborty, Mingxing Tan, Glenn Fung,
  Yin Li, and Vikas Singh.
\newblock {Nystr{\"o}mformer}: A {Nystr{\"o}m}-based algorithm for
  approximating self-attention.
\newblock In \emph{AAAI Conference on Artificial Intelligence (AAAI)},
  volume~35, pages 14138--14148, 2021.
\newblock \doi{10.1609/aaai.v35i16.17664}.

\bibitem[Xu et~al.(2024)Xu, Usuyama, Bagga, Zhang, Rao, Naumann, Wong, Gero,
  Gonz{\'a}lez, Gu, Xu, Wei, Wang, Ma, Wei, Yang, Li, Gao, Rosemon, Bower, Lee,
  Weerasinghe, Wright, Robicsek, Piening, Bifulco, Wang, and
  Poon]{xu2024gigapath}
Hanwen Xu, Naoto Usuyama, Jaspreet Bagga, Sheng Zhang, Rajesh Rao, Tristan
  Naumann, Cliff Wong, Zelalem Gero, Javier Gonz{\'a}lez, Yu~Gu, Yanbo Xu,
  Mu~Wei, Wenhui Wang, Shuming Ma, Furu Wei, Jianwei Yang, Chunyuan Li,
  Jianfeng Gao, Jaylen Rosemon, Tucker Bower, Soohee Lee, Roshanthi
  Weerasinghe, Bill~J. Wright, Ari Robicsek, Brian Piening, Carlo Bifulco,
  Sheng Wang, and Hoifung Poon.
\newblock A whole-slide foundation model for digital pathology from real-world
  data.
\newblock \emph{Nature}, 630\penalty0 (8015):\penalty0 181--188, 2024.
\newblock \doi{10.1038/s41586-024-07441-w}.

\bibitem[Yang et~al.(2024)Yang, Wang, and Chen]{yang2024mambamil}
Shu Yang, Yihui Wang, and Hao Chen.
\newblock {MambaMIL}: Enhancing long sequence modeling with sequence reordering
  in computational pathology.
\newblock In \emph{Medical Image Computing and Computer-Assisted Intervention
  (MICCAI)}, pages 296--306, 2024.
\newblock \doi{10.1007/978-3-031-72083-3_28}.

\bibitem[Yu and Huang(2019)]{yu2019slimmable}
Jiahui Yu and Thomas Huang.
\newblock Universally slimmable networks and improved training techniques.
\newblock In \emph{Proceedings of the IEEE/CVF International Conference on
  Computer Vision (ICCV)}, pages 1803--1811, 2019.
\newblock \doi{10.1109/ICCV.2019.00189}.

\bibitem[Zhang et~al.(2025{\natexlab{a}})Zhang, Jaume, Vaidya, Ding, and
  Mahmood]{zhang2025trident}
Andrew Zhang, Guillaume Jaume, Anurag Vaidya, Tong Ding, and Faisal Mahmood.
\newblock Accelerating data processing and benchmarking of {AI} models for
  pathology.
\newblock arXiv preprint arXiv:2502.06750, 2025{\natexlab{a}}.

\bibitem[Zhang et~al.(2022)Zhang, Meng, Zhao, Qiao, Yang, Coupland, and
  Zheng]{zhang2022dtfd}
Hongrun Zhang, Yanda Meng, Yitian Zhao, Yihong Qiao, Xiaoyun Yang, Sarah~E.
  Coupland, and Yalin Zheng.
\newblock {DTFD-MIL}: Double-tier feature distillation multiple instance
  learning for histopathology whole slide image classification.
\newblock In \emph{Proceedings of the IEEE/CVF Conference on Computer Vision
  and Pattern Recognition (CVPR)}, pages 18780--18790, 2022.
\newblock \doi{10.1109/CVPR52688.2022.01824}.

\bibitem[Zhang et~al.(2024)Zhang, Li, Sun, Zheng, Zhu, and
  Yang]{zhang2024acmil}
Yunlong Zhang, Honglin Li, Yunxuan Sun, Sunyi Zheng, Chenglu Zhu, and Lin Yang.
\newblock Attention-challenging multiple instance learning for whole slide
  image classification.
\newblock In \emph{European Conference on Computer Vision (ECCV)}, pages
  125--143, 2024.
\newblock \doi{10.1007/978-3-031-73668-1_8}.

\bibitem[Zhang et~al.(2025{\natexlab{b}})Zhang, Li, Sun, Shui, Li, Zhu, and
  Yang]{zhang2025aem}
Yunlong Zhang, Honglin Li, Yunxuan Sun, Zhongyi Shui, Jingxiong Li, Chenglu
  Zhu, and Lin Yang.
\newblock Aem: Attention entropy maximization for multiple instance learning
  based whole slide image classification, 2025{\natexlab{b}}.
\newblock URL \url{https://arxiv.org/abs/2406.15303}.

\bibitem[Zimmermann et~al.(2024)Zimmermann, Vorontsov, Viret, Casson,
  Zelechowski, Shaikovski, Tenenholtz, Hall, Klimstra, Yousfi, Fuchs, Fusi,
  Liu, and Severson]{zimmermann2024virchow2}
Eric Zimmermann, Eugene Vorontsov, Julian Viret, Adam Casson, Michal
  Zelechowski, George Shaikovski, Neil Tenenholtz, James Hall, David Klimstra,
  Razik Yousfi, Thomas Fuchs, Nicolo Fusi, Siqi Liu, and Kristen Severson.
\newblock {Virchow2}: Scaling self-supervised mixed magnification models in
  pathology.
\newblock arXiv preprint arXiv:2408.00738, 2024.

\end{thebibliography}

\appendix
% The tables and figures of the appendices are numbered by appendix (Table B.1), which tells them
% apart from those of the main text wherever they are cited.
\counterwithin{table}{section}
\counterwithin{figure}{section}
\section{The relaxed top-\texorpdfstring{$k$}{k} in closed form}
\label{sec:supp_relaxation}

\paragraph{Transport problem formulation.}
As proposed in \citet{xie2020topk}, we formulate soft top-$k$ that approximates the problem of selecting $k$ of $N$ tiles as an optimal transport (OT) problem with entropic regularization.
Posed as a maximization problem, OT addresses the problem of transporting mass from $A$ source bins, each with initial mass $a_i$, $i \in \{1, 2, \ldots, A\}$, to $B$ destination bins each with capacity $b_j$, $j \in \{1, 2, \ldots, B\}$, where the utility of transporting mass from source bin $i$ to destination bin $j$ is given by $U_{ij}$. Defining a plan matrix whose elements $P_{ij}$ give the amount of mass transported from source bin $i$ to destination bin $j$, the general form for OT with entropic regularization is given by
\begin{equation}
\begin{aligned}
  \max_{P} \; & \sum_{ij} P_{ij} U_{ij} - \tau \sum_{ij} P_{ij} \log P_{ij} \\
  \text{subject to} \; & \sum_{j} P_{ij} = a_i, \; i = 1, \ldots, A \\
  & \sum_{i} P_{ij} = b_j, \;  j = 1, \ldots, B
\end{aligned}
\label{eq:supp_ot_general}
\end{equation}
where $\tau$ is a parameter controlling the strength of the entropic regularization, which acts to spread the plan out more evenly among the bins.

In Xie \etal's formulation for relaxed top-$k$ selection from $N$ tiles, each of the $A=N$ tiles, $i$, is treated as a source bin with mass $a_i = 1$, and $B=2$ destination bins are defined, with the first bin ($j=1$) of capacity $b_1 = k$ representing selected tiles and the second ($j=2$) with capacity $b_2 = N-k$ representing unselected tiles. Where Xie \etal use a quadratic utility function, we instead more straightforwardly define the utility of selecting a tile to be equal to that tile's (adjusted) selection logit, $U_{i1} = \tilde{s}_i$, and the utility of not selecting a tile to be zero, $U_{i2} = 0$, giving

\begin{equation}
\begin{aligned}
  \max_{P} \; & \sum_{i} P_{i1} \tilde{s}_i - \tau \sum_{ij} P_{ij} \log P_{ij} \\
  \text{subject to} \; & P_{i1} + P_{i2} = 1, \;  i = 1, \ldots, N \\
  & \sum_{i} P_{i1} = k,
\end{aligned}
\label{eq:supp_ot_topk}
\end{equation}
and the second column constraint ($\sum_i P_{i2} = N - k$) is redundant. Note that as the entropic regularization $\tau \rightarrow 0$, the standard top-$k$ problem is recovered because the unregularized problem has a trivial solution of assigning $P_{i1} = 1$ if $\tilde{s}_i$ is in the set of top-$k$ values, and $P_{i1} = 0$ otherwise. In the presence of entropic regularization, $P_{ij}$ are no longer binary but represent a ``soft'' indicator for the tile's assignment to the selected and unselected bins.

Derivation of the standard Sinkhorn method proceeds to solve the constrained optimization problem in (\ref{eq:supp_ot_topk}) by defining a Lagrangian with Lagrange multipliers for each constraint. However, for the $B=2$ case we simplify by reparameterizing with $P_{i1} = w_i$, and $P_{i2} = 1 - w_i$ and removing the row constraints, giving
\begin{equation}
\begin{aligned}
  \max_{w} \; & \sum_{i} w_{i} \tilde{s}_i - \tau \sum_{i} \left(w_i \log w_i + (1 - w_i)\log(1 - w_i)\right)\\
  \text{subject to} \; & \sum_{i} w_{i} = k.
\end{aligned}
\label{eq:supp_ot_reparam}
\end{equation}

We then follow the standard process for solving (\ref{eq:supp_ot_reparam}) using Lagrange multipliers. We define a single multiplier $\mu$ for the remaining constraint and consider the Lagrangian
\[
\begin{aligned}
\mathcal{L}(w, \mu) =& \sum_{i} w_{i} \tilde{s}_i \\
  & - \tau \sum_{i} \Big(w_i \log w_i + (1 - w_i)\log(1 - w_i)\Big) \\
  & + \mu \left(\sum_{i} w_i - k \right).
\end{aligned}
\]
As usual, the solution to the original constrained optimization problem occurs where the derivative of the Lagrangian is zero, i.e. $\frac{\partial \mathcal{L}}{\partial w_i} = 0$, requiring
\[
\tilde{s}_i - \tau \left(\log w_i - \log (1 - w_i)\right) + \mu = 0
\]
rearranging,
\[
\log\left(\frac{w_i}{1-w_i}\right)= \frac{\tilde{s}_i + \mu}{\tau},
\]
and then arriving at an expression for $w_i$,
\begin{align}
w_i &= \frac{\exp\big((\tilde{s}_i + \mu)/\tau\big)}{1 + \exp\big((\tilde{s}_i + \mu)/\tau\big)} \\
&= \sigma\left(\frac{\tilde{s}_i + \mu}{\tau}\right),
\label{eq:supp_w_closed_form}
\end{align}
where $\sigma$ is the logistic function, as reported in the main text.

However, it remains to find the value of the Lagrange multiplier, $\mu$. Combining (\ref{eq:supp_w_closed_form}) and the constraint $\sum_i w_i = k$ from (\ref{eq:supp_ot_reparam}), gives
\begin{equation}
\sum_i \sigma \left(\frac{\tilde{s}_i + \mu}{\tau}\right) = k.
\label{eq:supp_mu_constraint}
\end{equation}
To solve this, we first define
\begin{equation}
F(\tilde{s}, \mu) = \sum_i \sigma \left(\frac{\tilde{s}_i + \mu}{\tau}\right) - k
\label{eq:supp_resid_function}
\end{equation}
which is a smooth, monotonically increasing function of $\mu$ with a single root.
We can therefore find the root of $F$ via interval bisection on (\ref{eq:supp_resid_function}). In our implementation we use a fixed 50 iterations. With the value of $\mu$ available, the final step is to calculate $w_i$ with (\ref{eq:supp_w_closed_form}).

\paragraph{Restoring the gradient through \texorpdfstring{$\mu$}{mu}.}
We now have an efficient way to find $\mu$ and use it to calculate the ``soft'' indicator variables $w_i$. But the efficiency of this implementation depends on detaching the bisection iterations from the auto-differentiation process. Using the resulting $\mu$ directly in the forward pass would lead to incorrect gradients $\frac{\partial w_i}{\partial \tilde{s}_j}$ because the dependence of $\mu$ on all $\tilde{s}$ would be ignored. Fortunately, although $\mu$ itself does not have a closed-form solution, we can find a closed-form expression for its gradients $\frac{\partial \mu}{\partial \tilde{s}_j}$ via implicit differentiation with $\mu = \mu(\tilde{s}_1,\dots,\tilde{s}_N)$ defined only implicitly by the constraint (\ref{eq:supp_mu_constraint}).
 
The expression $F$ defined in (\ref{eq:supp_resid_function}) is identically equal to zero and so for all $j$ the total derivative with respect to $\tilde{s}_j$ follows
\begin{equation}
\frac{d}{d \tilde{s}_j} F(\tilde{s}, \mu(\tilde{s})) = 0 .
\label{eq:supp_total_derivative}
\end{equation}
Expanding (\ref{eq:supp_total_derivative}) using the multi-variable chain rule
\[
\frac{\partial F}{\partial \tilde{s}_j} + \frac{\partial F}{\partial \mu} \frac{\partial \mu}{\partial \tilde{s}_j} = 0 
\]
Rearranging to give an expression for $\frac{\partial \mu}{\partial \tilde{s}_j}$, which are the derivatives we need for backpropagation gives
\begin{equation}
\frac{\partial \mu}{\partial \tilde{s}_j} = - \frac{\partial F/\partial \tilde{s}_j}{\partial F/\partial \mu}.
\label{eq:supp_derivatives}
\end{equation}

The partial derivative, $\partial F / \partial \mu$, on the denominator may be found using the fact that the logistic sigmoid $\sigma(z)$ satisfies $\frac{d}{dz} \sigma(z) = \sigma(z)\bigl(1 - \sigma(z)\bigr)$. Therefore

\begin{align}
\frac{\partial F}{\partial \mu} =& \frac{\partial}{\partial \mu} \sum_i \sigma\left(\frac{\tilde{s}_i + \mu}{\tau} \right)\\
=& \frac{1}{\tau} \sum_i \sigma\left(\frac{\tilde{s}_i + \mu}{\tau} \right) \left(1 - \sigma\left(\frac{\tilde{s}_i + \mu}{\tau} \right)\right)\\
=& \frac{1}{\tau} \sum_i w_i\left(1 - w_i\right)
\label{eq:supp_dfdu}
\end{align}

In practice, once the value of $\mu$ (without gradients) has been found via interval bisection, we re-enable auto-differentiation and calculate a new variable $\tilde{\mu}$,

\begin{equation}
  \tilde{\mu} = \mu - \frac{F(\tilde{s}, \mu)}{\partial F / \partial \mu},
  \label{eq:supp_newton}
\end{equation}
which expanded using (\ref{eq:supp_resid_function}) and (\ref{eq:supp_dfdu}) gives
\begin{equation}
  \tilde{\mu} = \mu - \frac{\sum_i w_i - k}{\frac{1}{\tau} \sum_i w_i\left(1 - w_i\right)}.
  \label{eq:supp_newton_expanded}
\end{equation}

When $\mu$ is a good approximation for the root of $F$ obtained via bisection, $F(\tilde{s}, \mu) \approx 0$ so $\tilde{\mu} \approx \mu$. However $\tilde{\mu}$ has the correct gradients, as given by (\ref{eq:supp_derivatives}). We then continue to use $\tilde{\mu}$ to re-calculate $w_i$ and continue the forward pass.

\section{Datasets and preprocessing}
\label{sec:supp_cohorts}

\sectionref{sec:experiments} evaluates Ixtli on six datasets that cover biomarker prediction, cancer subtyping and metastasis detection, the last chosen because its label can depend on a lesion of a few cells.
This appendix gives, for each dataset, where the slides come from, what the label is and how the data can be obtained, and then the preprocessing, which every method shares.

\begin{table}[t]
  \centering
  \setlength{\tabcolsep}{4pt}
  \caption{The six datasets. A slide counts if it has tiles at $20\times$ and a label, and every slide is in the test partition of one of the ten folds. The slides per class are in the order ER$-$/ER$+$, HGSC/LGSC/EC/CC/MC, classical/basal-like, KIRC/KIRP/KICH and negative/metastasis. Every dataset is unbalanced, and the rarest ovarian subtypes hold 37 and 39 images.}
  \label{tab:cohorts}
  \begin{tabular}{@{}llrlr@{}}
    \toprule
    Dataset & Task & Slides & Grouping & Slides per class \\
    \midrule
    TCGA-BRCA ER & ER status & 1{,}049 & patient (990) & 232/817 \\
    Haiti ER & ER status & 2{,}782 & patient (1{,}232) & 1{,}098/1{,}684 \\
    UBC-OCEAN & ovarian subtype & 497 & image & 211/37/117/93/39 \\
    Pancan & pancreatic subtype & 340 & patient (181) & 214/126 \\
    TCGA-RCC & renal subtype & 936 & case & 519/296/121 \\
    CAMELYON17 & metastasis & 499 & patient (100) & 318/181 \\
    \bottomrule
  \end{tabular}
\end{table}

\paragraph{TCGA-BRCA ER.}
The diagnostic H\&E slides of the TCGA breast cohort~\cite{tcga2012brca,weinstein2013tcga}, 1{,}049 slides of 990 patients.
The label is the estrogen-receptor status of the tumor recorded in the clinical data, which comes from immunohistochemistry.

\paragraph{Haiti ER.}
H\&E whole-slide images of breast cancer patients treated at H\^opital Universitaire de Mirebalais, the teaching hospital of Zanmi Lasante in Haiti, described by \citet{pulido2025espwa}.
The tissue was fixed and embedded at the hospital, sectioned and stained at a partner laboratory in the United States, and scanned with a KFBIO KF-PRO-005 scanner at $40\times$.
The ER status of every case was determined by immunohistochemistry at the same laboratory and is the label.
We use the 2{,}782 slides of 1{,}232 patients that passed quality control, primary tumors and lymph-node metastases, of which 1{,}684 are ER-positive and 1{,}098 ER-negative.
The data are not public and are shared de-identified under a material transfer agreement, after review by the institutional review board of their institution~\cite{pulido2025espwa}.

\paragraph{UBC-OCEAN.}
The training images of the ovarian-carcinoma subtype challenge~\cite{asadi2024ocean}, built on the cohort of \citet{farahani2022ovarian}.
The challenge released whole-slide images and tissue microarrays as PNG files, with five subtypes, high-grade serous, low-grade serous, endometrioid, clear-cell and mucinous carcinoma.
We use the 497 whole-slide images for which tile coordinates exist, with the thumbnails of the challenge, and encode their tiles at the coordinates of the challenge's preprocessing.
The folds put each image in the test partition once.

\paragraph{Pancan.}
H\&E slides of 181 patients with pancreatic ductal adenocarcinoma, 340 slides, of which 259 are liver metastases, 30 primary tumors and the rest other sites.
The label is the subtype that PurIST~\cite{rashid2020purist} assigns from the RNA expression of the tumor, classical for 214 slides and basal-like for 126.
The tiles are encoded with CONCH v1.5 at the coordinates of the dataset's earlier H-optimus-0 features.
The data are not public and are shared de-identified with non-profit institutions and academic researchers on request.

\paragraph{TCGA-RCC.}
The diagnostic H\&E slides of TCGA-KIRC, TCGA-KIRP and TCGA-KICH, 936 slides, with the TCGA project of each case as its subtype.
Two single-level files without a pyramid are left out, and the folds are grouped by case.

\paragraph{CAMELYON17.}
The 500 training slides of the challenge~\cite{bandi2019camelyon17,litjens2018camelyon}, sentinel lymph nodes of 100 breast cancer patients from five centers.
Each slide is labeled negative (318) or as containing isolated tumor cells, a micrometastasis or a macrometastasis (182), and the slides of one patient can carry different labels.
One slide has no tissue tile and is left out.
It is one of the 50 slides with lesion annotations, and \appendixref{sec:supp_camelyon} uses the other 49.

\paragraph{Tiles, features and thumbnails.}
Tissue is segmented with the segmenter of TRIDENT~\cite{zhang2025trident} and tiled at $20\times$ into $256 \times 256$ px tiles without overlap.
Every tile is encoded once with CONCH v1.5~\cite{ding2025titan} at 448 px, the input size of the encoder, in float16, and Virchow2~\cite{zimmermann2024virchow2} and H-optimus-0~\cite{saillard2024hoptimus} encode the same tiles at 224 px.
The thumbnail is read with OpenSlide~\cite{goode2013openslide} from the pyramid level closest to 1024 px and resized to a $1024 \times 1024$ square, and the position of each tile on it follows from its level-0 coordinates and the level-0 size of the slide.
For the competitors, the $10\times$ and $5\times$ tiles lie on grids aligned with the $20\times$ tiles, so that a $10\times$ tile covers $2 \times 2$ tiles at $20\times$ and a $5\times$ tile $4 \times 4$, and are encoded with CONCH v1.5 at their magnification.
The $1.25\times$ view of a $20\times$ tile that HDMIL reads is a $16 \times 16$ px image read from the pyramid.
Every method therefore reads the same tiles and the same features, and the comparison of \sectionref{sec:experiments} measures how the tiles are chosen and classified, not how they are prepared.

\section{Baselines and competitors}
\label{sec:supp_baselines}

\tableref{tab:main} compares Ixtli with eight full-bag models, four selections that need no training, a classifier of the thumbnail and six efficient methods.
This appendix gives the settings of each, so that the comparison can be reproduced.
Every model reads the same CONCH v1.5 features and the same folds, chooses its checkpoint on the validation partition of the fold, and is trained once, with seed $32 + k$ on fold $k$.
The training settings follow each paper and are not tuned on our folds.
\tableref{tab:taxonomy} sets out what each efficient method sees before it chooses tiles, the encoder passes it makes, and how its selector is trained.
\begin{table}[t]
  \centering
  \setlength{\tabcolsep}{4pt}
  \caption{What each method sees before it chooses tiles, the encoder passes it makes on a slide of $N$ tiles, and how its selector is trained.
  HDMIL and LRMIL train in two stages and ADMIL in three.
  ATS and Ixtli choose from a low-resolution image of the whole slide and read nothing else before the $k$ tiles.
  LRMIL chooses no tile and classifies the slide from every tile at $10\times$.}
  \label{tab:taxonomy}
  \begin{tabular}{@{}l>{\raggedright\arraybackslash}p{2.9cm}l>{\raggedright\arraybackslash}p{3cm}>{\raggedright\arraybackslash}p{2.9cm}@{}}
    \toprule
    Method & Sees before choosing & Passes at $20\times$ & Other passes & Selector trained by \\
    \midrule
    Full-bag MIL & every tile & $N$ & -- & -- \\
    ATS & the thumbnail & $k$ & 1 thumbnail & classification loss \\
    ZoomMIL & every tile at $5\times$ & $4k$ & $N/16$ at $5\times$, $4k$ at $10\times$ & classification loss \\
    HDMIL & $1.25\times$ view of every tile & 21 to 97\% of $N$ & $N$ views at $1.25\times$ & distillation \\
    ADMIL & $20\times$ image of every tile & $k$ & $N$ views at $20\times$ & distillation \\
    EAGLE & $20\times$ image of every tile & $k$ & $N$ with CTransPath & not trained (CHIEF) \\
    LRMIL & no selection & 0 & $N/4$ at $10\times$ & -- \\
    Ixtli & the thumbnail & $k$ & 1 thumbnail & classification loss, alignment \\
    \bottomrule
  \end{tabular}
\end{table}

\paragraph{Full-bag models.}
ABMIL is the head of Ixtli trained on every tile, so the difference between the two measures the selection alone.
ABMIL and CLAM-SB share the trainer of CLAM, with Adam at learning rate $10^{-4}$ and weight decay $10^{-5}$, one slide per step, at most 200 epochs, and early stopping with patience 20 from epoch 50.
ABMIL is CLAM-SB with the bag loss alone and without dropout.
CLAM-SB and CLAM-MB add the instance loss with bag weight 0.7, eight sampled tiles per class and dropout 0.25.
The seven other models check that the result does not depend on the aggregator, and DSMIL, ACMIL, TransMIL, DTFD-MIL and MambaMIL are each trained with their recommended settings.
DSMIL is trained with Adam ($\beta = (0.5, 0.9)$) at learning rate $10^{-4}$ and weight decay $10^{-3}$, with a cosine schedule to $5 \times 10^{-6}$, for 50 epochs with patience 10.
ACMIL is trained with AdamW at learning rate $10^{-4}$ and weight decay $10^{-5}$, with a cosine schedule, for 100 epochs with patience 20, with five attention branches and ten masked tiles per branch at mask rate 0.6.
TransMIL is trained with Lookahead RAdam at learning rate $2 \times 10^{-4}$ and weight decay $10^{-5}$ for 200 epochs with patience 10, and the Nystr\"om approximation of the released code~\cite{xiong2021nystromformer} is replaced by exact scaled dot-product attention, with the same pyramid position encoding generator and class token.
DTFD-MIL is trained with Adam at learning rate $10^{-4}$ and weight decay $10^{-4}$, the learning rate multiplied by 0.2 at epoch 100, gradient clipping at 5, for 200 epochs with patience 20, with four pseudo-bags per slide and attention-feature selection in both tiers.
MambaMIL is trained with Adam at learning rate $2 \times 10^{-4}$ and weight decay $10^{-5}$ for 200 epochs with patience 20 after epoch 50 and class-balanced sampling, with two sequence-reordering Mamba layers of width 512, state size 16 and reordering rate 5 over the tiles in raster order.
Every model keeps the checkpoint of lowest validation loss.

\paragraph{Selections without training.}
The four selections without training are applied at inference to the trained full-bag model, so they measure what the choice of tiles adds to the same classifier.
Random tiles are $k$ tiles sampled uniformly without replacement.
The regular grid takes the tiles closest to a lattice of $k$ points over the tissue, with a random offset.
The hematoxylin top-$k$ estimates the stain vectors of the thumbnail per slide~\citep{macenko2009method}, smooths the hematoxylin concentration with $\sigma = 8$ px, reads it on the $336 \times 336$ grid of the score map and takes the $k$ tiles of highest density.
The oracle attention top-$k$ takes the $k$ tiles of highest attention of the full-bag model, which attends over every tile.
Random tiles and the grid are sampled 30 times per slide and budget, and every metric is averaged over the samples.

\paragraph{Thumbnail classifier.}
The thumbnail CNN measures what the thumbnail alone tells about the label.
It is a ResNet-34 initialized from ImageNet and trained on the 1024 px thumbnails, with flips and quarter turns as augmentation, with Adam at learning rate $10^{-4}$ in batches of 16, keeping the checkpoint of lowest validation loss.

\paragraph{ZoomMIL.}
ZoomMIL is used as released, with one change to its inputs.
The released model~\cite{thandiackal2022zoommil} works on three magnifications, $5\times$, $10\times$ and $20\times$.
Every $5\times$ cell of the tissue is encoded, a gated attention per level pools the level, a second gated attention scores the tiles to zoom into, and the $k$ tiles of highest score are expanded into their $2 \times 2$ children at the next magnification.
The $5\times$ and $10\times$ grids are aligned on the $20\times$ tiles, so that a $5\times$ cell holds $4 \times 4$ tiles and a cell at the border of the tissue can lack children.
A missing child is a zero row with weight 0 in every softmax, so it is neither attended nor zoomed into while existing children remain.
The released preprocessing encodes every child, tissue or not, and the change restricts the children to the tissue tiles.
This is why ZoomMIL with $k = 16$ reads 54 tiles at $20\times$ on TCGA-BRCA and 52 on Haiti rather than 64.
Training follows the released configuration, with Adam at learning rate $10^{-4}$ without weight decay, the learning rate multiplied by 0.8 after 5 epochs without improvement, dropout 0.25, the perturbed top-$k$ with $\sigma = 2 \times 10^{-3}$ and 100 samples, class-balanced sampling with replacement and at most 100 epochs.
We keep the checkpoint of lowest validation loss and stop after 20 epochs without improvement, where the released trainer runs the 100 epochs.

\paragraph{HDMIL.}
HDMIL is trained with its published settings, and one of them, the rule that saves no checkpoint before epoch 50, is what costs it on our features.
We use the released two-stage model~\cite{dong2025hdmil}.
The first stage, DMIN, is CLAM-MB with Chebyshev Kolmogorov--Arnold network (KAN) classifiers of degree 12 with Xavier initialization and, in training, a hard Gumbel-sigmoid mask per class, at temperature 0.7 and threshold 0.5 with a straight-through gradient, whose kept bag is classified too.
Its loss is $0.7\,\mathrm{CE} + 0.3\,\mathcal{L}_{\mathrm{inst}} + 0.5\,\mathrm{KL} + 0.5\,\mathrm{MSE}(M_{\mathrm{kept}}, M) + 2\,\mathrm{MSE}(\text{keep rate}, r)$, with the target keep rate $r$ released for each dataset, 0.7 on the breast datasets and 0.6 on CAMELYON17.
The second stage, LIPN, is MobileNetV4-conv-tiny~\cite{qin2024mobilenetv4} on the $16 \times 16$ px view at $1.25\times$ of every tile, distilled from the masks of DMIN with an L1 loss plus the squared difference of the keep rates, with DMIN frozen but in training mode, as released.
At inference the masks of LIPN choose the tiles that are encoded, and DMIN classifies them per class.
DMIN is trained as released, with Adam at learning rate $3 \times 10^{-4}$ and weight decay $10^{-5}$, 32 sampled tiles per class and up to 200 epochs, keeping the checkpoint of lowest validation loss from epoch 50 on, with early stopping at patience 20 from then, and LIPN with Adam at learning rate $10^{-4}$ and patience 5.
We changed the released code to read the folds from our split files by slide id, to take the keep rate as the union of the masks over the classes, and to drop the subtyping term on the binary tasks.
The cost of the checkpoint rule shows in the validation curve.
The validation AUROC of DMIN on TCGA-BRCA peaks between epochs 2 and 39, at 0.916 on average over the folds, and is 0.883 at the epoch the rule keeps, where the training loss is 0.12.
CLAM-MB, which is DMIN without its KAN classifiers and masks, trained with the rule of CLAM, which saves from the first epoch, reaches 0.899 (\tableref{tab:main}).

\paragraph{Attention sampling (ATS).}
ATS is the method closest to Ixtli in what it sees, and its released code~\cite{katharopoulos2019ats} is used with the settings of the paper's histopathology experiment.
The attention network is three $3 \times 3$ convolutions with 8, 8 and 1 channels on the 1024 px thumbnail.
The probability of a tile is the softmax mass of the attention on the thumbnail pixels it covers, over the pixels of the tissue tiles, smoothed with $10^{-5}$, and $k$ tiles are sampled without replacement.
A linear classifier reads the estimate of their expected feature, with the released estimator and its gradient, and an entropy regularizer of weight 0.01 is added to the loss.
Training uses Adam at learning rate $10^{-3}$ with the norm of each gradient clipped at 1, 30{,}000 updates of 32 slides, and the released brightness and contrast augmentation of the thumbnail.
The CONCH v1.5 features of the sampled tiles take the place of its feature network trained from pixels, as for every method, and the sampling is restricted to the tissue tiles, the positions that have features.
One model is trained at $k = 64$, the budget at which Ixtli is validated, with the checkpoint of highest validation AUROC evaluated every 500 updates, and it classifies each test slide from 30 samples at every budget, as Ixtli does.

\paragraph{ADMIL.}
ADMIL~\cite{stothers2026admil} has no released code, and our implementation follows its paper.
The teacher is a non-gated ABMIL on every tile, with a tanh attention of width 512 and a head with one hidden layer of 512, trained with AdamW for 40 epochs at learning rate $10^{-4}$ and weight decay $10^{-4}$, with cosine decay, dropout 0.1, the gradient norm clipped at 1 and the class-balanced cross-entropy, keeping the checkpoint of highest validation AUROC.
PriorNet is an EfficientNet-B0 from ImageNet with a scalar output on the image of each $20\times$ tile resized to 224 px.
It is trained for 20 epochs with AdamW at learning rate $10^{-4}$ and weight decay $10^{-5}$, with cosine decay, dropout 0.2 and the same clipping, on the KL divergence from the teacher's attention over a sample of each slide, a tenth of its tiles, half of highest attention and half sampled from the rest, both distributions taken over the sample, keeping the checkpoint of lowest validation KL.
The students have the form of the teacher and are trained at learning rate $10^{-3}$ on the $k$ tiles of highest PriorNet score of each slide, one student per budget of the curve.
At inference PriorNet scores every tile and the student reads the top $k$.
Where the paper leaves a choice open, we set $\epsilon = 10^{-8}$ in the KL, take the sample of a slide once per fold, store the tiles as JPEG at quality 90, run PriorNet in chunks of 128 tiles with the running statistics of batch normalization updated once per slide, and use CONCH v1.5 in place of its Virchow2, as for every method.
On the test slides, the scores of PriorNet and the attention of the teacher agree with a Spearman correlation of 0.70 on TCGA-BRCA ER, 0.74 on Haiti ER, 0.68 on UBC-OCEAN, 0.70 on TCGA-RCC and 0.62 on CAMELYON17, within the 0.58 to 0.84 that the paper reports.

\paragraph{EAGLE.}
The selector of EAGLE is not trained for the task, and we evaluate it at the 25 tiles of its paper as well as at every budget.
We use the released code~\cite{neidlinger2026eagle}.
CTransPath~\cite{wang2022ctranspath}, with the weights EAGLE takes from STAMP, encodes the image of every $20\times$ tile resized to 224 px, the JPEG tiles of ADMIL, and the attention network of the slide encoder CHIEF~\cite{wang2024chief}, with its released weights and no further training, scores every tile from these features.
The slide is represented by the mean of the CONCH v1.5 features of the $k$ tiles of highest score, and an MLP of 768 to 256 units with SiLU and dropout 0.5 classifies it.
The MLP is trained as released, with AdamW at weight decay $10^{-2}$, batches of 64 slides, 32 epochs of a one-cycle schedule with maximum learning rate $10^{-4}$ and the class-weighted cross-entropy, keeping the checkpoint of lowest validation loss with early stopping after 8 epochs.
The paper chooses 25 tiles at 2 microns per pixel and encodes them with Virchow2.
We choose among the $20\times$ tiles of the features, a setting its paper also reports, encode them with CONCH v1.5 as for every method, and train one MLP per budget of the curve, from 4 to 4{,}096 tiles, and one at 25 tiles.
At 25 tiles EAGLE obtains 0.864 AUROC on TCGA-BRCA ER and 0.789 on Haiti ER, against 0.872 and 0.790 at 256.

\paragraph{LRMIL.}
The first stage of LRMIL, which fine-tunes the encoder, is not reproduced, since every method reads the same frozen features.
We use the released model~\cite{shin2026lrmil} for the other two stages.
The teacher is the attention MIL of the released code, an attention of hidden width 128 and a linear classifier, trained on the $20\times$ features with the cross-entropy.
The student is the same model with an instance classifier, trained on the features of every $10\times$ tile.
A $10\times$ tile covers $2 \times 2$ tiles at $20\times$, so the guided attention of a tile is the mean of the teacher's attention logits over them.
The loss is $\mathrm{CE} + 0.5\,\mathrm{KL}(\text{teacher} \,\|\, \text{student logits}) + 0.5\,\mathrm{KL}(\text{guided} \,\|\, \text{student attention}) + 0.3\,\mathcal{L}_{\mathrm{hard}}$, both divergences at temperature 1, where $\mathcal{L}_{\mathrm{hard}}$ is the cross-entropy of the instance classifier on the four tiles of highest guided attention, labeled 1, and the four of lowest, labeled 0.
Both models are trained as in the paper and the released code, with Adam at learning rate $10^{-4}$, one slide per step, at most 200 epochs, patience 20 and the checkpoint of highest validation AUROC.
At inference the student reads the $10\times$ tiles alone, $N/4$ passes per slide, and selects none.
The first stage would fine-tune a copy of the encoder on the low-magnification tiles so that their tokens match those of the $20\times$ tiles.
In the paper's ablation it raises the AUC of the low-resolution student by 0.2 to 0.9 points, against 1.0 to 2.2 for the distillation losses that we do train.

\section{Additional results}
\label{sec:supp_results}

The comparison of \sectionref{sec:results} uses one encoder, one dataset for the ablations and a single sample of tiles for each prediction.
This appendix gives the standard deviations and the paired tests behind \tableref{tab:main}, the tile budget that each dataset needs and the accuracy against compute on the four datasets that \figureref{fig:pareto} does not show, repeats the comparison with two other encoders, extends the ablations to five datasets and measures the variation between samples, and then shows what the selector picks, on the score maps of four slides and against the tissue annotations of BCSS.
Under each change Ixtli stays close to the full bag at 256 tiles and above random tiles at 4, and its tiles fall on the tumor more often than random tiles do.

\paragraph{Standard deviations.}
\tableref{tab:main_sd} gives the standard deviation over the ten folds of every AUROC in \tableref{tab:main}.
Over the efficient methods and the full-bag models, the spread is 0.04 to 0.06 on the two ER datasets, 0.07 to 0.11 on Pancan, the smallest dataset, up to 0.11 on CAMELYON17 and 0.02 or less on UBC-OCEAN and TCGA-RCC, and the differences of \sectionref{sec:results} are read against it.
\begin{table}[t]
  \centering
  \setlength{\tabcolsep}{5pt}
  \caption{Standard deviation over the ten folds of the test AUROC of \tableref{tab:main}, same rows and columns.}
  \label{tab:main_sd}
  \begin{tabular}{@{}lcccccc@{}}
\toprule
Method & BRCA & Haiti & OCEAN & Pancan & RCC & CAM17 \\
\midrule
\textit{Efficient methods} \\
Ixtli (ours) & 0.039 & 0.050 & 0.009 & 0.100 & 0.006 & 0.057 \\
ZoomMIL & 0.051 & 0.050 & 0.015 & 0.096 & 0.004 & 0.041 \\
LRMIL & 0.036 & 0.042 & 0.012 & 0.103 & 0.007 & 0.107 \\
ADMIL & 0.043 & 0.042 & 0.011 & 0.113 & 0.006 & 0.058 \\
HDMIL & 0.049 & 0.047 & 0.020 & 0.082 & 0.008 & 0.041 \\
EAGLE & 0.047 & 0.049 & 0.020 & 0.074 & 0.012 & 0.080 \\
ATS & 0.052 & 0.057 & 0.014 & 0.112 & 0.011 & 0.059 \\
\midrule
\textit{Baselines} \\
Oracle top-$k$ & 0.042 & 0.038 & 0.012 & 0.091 & 0.007 & 0.035 \\
Regular grid & 0.045 & 0.041 & 0.016 & 0.087 & 0.008 & 0.067 \\
Random tiles & 0.047 & 0.042 & 0.018 & 0.087 & 0.008 & 0.070 \\
Hematoxylin & 0.037 & 0.051 & 0.033 & 0.091 & 0.027 & 0.114 \\
Thumbnail & 0.035 & 0.082 & 0.055 & 0.112 & 0.019 & 0.109 \\
\midrule
\textit{Full-bag models} \\
ABMIL & 0.044 & 0.041 & 0.014 & 0.089 & 0.008 & 0.032 \\
DTFD-MIL & 0.041 & 0.048 & 0.012 & 0.100 & 0.008 & 0.030 \\
ACMIL & 0.043 & 0.043 & 0.010 & 0.072 & 0.006 & 0.038 \\
CLAM-SB & 0.043 & 0.050 & 0.010 & 0.084 & 0.006 & 0.033 \\
CLAM-MB & 0.041 & 0.045 & 0.010 & 0.079 & 0.007 & 0.043 \\
DSMIL & 0.052 & 0.037 & 0.016 & 0.106 & 0.007 & 0.036 \\
MambaMIL & 0.055 & 0.037 & 0.016 & 0.100 & 0.006 & 0.060 \\
TransMIL & 0.041 & 0.043 & 0.010 & 0.092 & 0.005 & 0.051 \\
\bottomrule
\end{tabular}

\end{table}

\paragraph{Paired tests.}
\label{sec:supp_tests}
\tableref{tab:tests,tab:tests_more,tab:tests_rest} give the paired tests behind the comparisons of \sectionref{sec:results}.
For each comparison we report the difference of the AUROC of the pooled test slides, its 95\% interval from 1{,}000 paired bootstrap resamples of the patients~\cite{efron1993bootstrap}, each taking every slide of the patients it includes, and the number of folds in which Ixtli was higher.
The $p$-values of the bootstrap and of the Wilcoxon signed-rank test over the ten folds~\cite{wilcoxon1945} are adjusted over the comparisons of each dataset with the method of \citet{holm1979}.
HDMIL top-$k$ is our modification of HDMIL that keeps the $k$ tiles of highest score of its low-resolution network, so that it takes a budget.
At 256 tiles, the interval of the difference between Ixtli and the full bag contained zero on TCGA-BRCA ER, Haiti ER, Pancan and TCGA-RCC, lay above zero on UBC-OCEAN and lay below zero on CAMELYON17.
Its lower end was $-0.009$ or higher on four of the datasets and $-0.027$ on Pancan, the smallest dataset.
\begin{table}[p]
  \centering
  \setlength{\tabcolsep}{4pt}
  \caption{Paired tests on TCGA-BRCA ER and Haiti ER. Difference of the pooled AUROC between Ixtli and each reference at the number of tiles given, its 95\% patient-bootstrap interval, the folds of ten in which Ixtli was higher, and the Holm-adjusted $p$-values of the bootstrap and of the Wilcoxon test. Bold: bootstrap $p < 0.05$.}
  \label{tab:tests}
  \fitwidth{\begin{tabular}{lrcrrr}
\toprule
Ixtli \ldots & \begin{tabular}[b]{@{}c@{}}$\Delta$\\AUROC\end{tabular} & \begin{tabular}[b]{@{}c@{}}95\%\\interval\end{tabular} & Folds & \begin{tabular}[b]{@{}c@{}}$p$\\bootstrap\end{tabular} & \begin{tabular}[b]{@{}c@{}}$p$\\Wilcoxon\end{tabular} \\
\midrule
\addlinespace
\multicolumn{6}{l}{\textit{TCGA-BRCA ER}} \\
vs full bag (ABMIL), 256 & +0.004 & [$-$0.008, 0.016] & 4/10 & 1.000 & 1.000 \\
vs full bag (CLAM-SB), 256 & +0.004 & [$-$0.007, 0.017] & 4/10 & 1.000 & 1.000 \\
vs random, 256 & +0.008 & [$-$0.003, 0.018] & 7/10 & 0.650 & 1.000 \\
vs oracle top-$k$, 256 & +0.017 & [0.003, 0.031] & 9/10 & 0.234 & 0.195 \\
vs ATS, 256 & +0.019 & [0.002, 0.036] & 7/10 & 0.234 & 0.516 \\
vs ZoomMIL, 256 & +0.015 & [$-$0.004, 0.033] & 7/10 & 0.636 & 1.000 \\
vs HDMIL & \textbf{+0.037} & [0.018, 0.058] & 10/10 & 0.016 & 0.031 \\
vs HDMIL top-$k$, 256 & \textbf{+0.058} & [0.032, 0.084] & 8/10 & 0.016 & 0.164 \\
vs ADMIL, 256 & \textbf{+0.043} & [0.023, 0.065] & 8/10 & 0.016 & 0.164 \\
vs EAGLE, 256 & \textbf{+0.024} & [0.010, 0.039] & 10/10 & 0.016 & 0.031 \\
vs ZoomMIL, 16 & +0.000 & [$-$0.016, 0.016] & 5/10 & 1.000 & 1.000 \\
vs random, 4 & \textbf{+0.090} & [0.074, 0.106] & 10/10 & 0.016 & 0.031 \\
vs oracle top-$k$, 4 & \textbf{+0.050} & [0.026, 0.075] & 7/10 & 0.016 & 0.516 \\
vs ATS, 4 & \textbf{+0.042} & [0.027, 0.059] & 9/10 & 0.016 & 0.051 \\
vs ADMIL, 4 & +0.022 & [0.001, 0.043] & 5/10 & 0.294 & 1.000 \\
vs EAGLE, 4 & +0.014 & [$-$0.005, 0.036] & 7/10 & 0.650 & 0.246 \\
\addlinespace
\multicolumn{6}{l}{\textit{Haiti ER}} \\
vs full bag (ABMIL), 256 & +0.007 & [$-$0.009, 0.023] & 6/10 & 1.000 & 1.000 \\
vs full bag (CLAM-SB), 256 & +0.013 & [$-$0.002, 0.029] & 8/10 & 1.000 & 1.000 \\
vs random, 256 & +0.016 & [0.000, 0.031] & 6/10 & 0.468 & 1.000 \\
vs oracle top-$k$, 256 & +0.011 & [$-$0.007, 0.028] & 5/10 & 1.000 & 1.000 \\
vs ATS, 256 & \textbf{+0.029} & [0.011, 0.047] & 9/10 & 0.022 & 0.070 \\
vs ZoomMIL, 256 & +0.020 & [0.003, 0.038] & 8/10 & 0.300 & 0.408 \\
vs HDMIL & \textbf{+0.054} & [0.031, 0.077] & 9/10 & 0.016 & 0.055 \\
vs HDMIL top-$k$, 256 & \textbf{+0.088} & [0.059, 0.117] & 10/10 & 0.016 & 0.031 \\
vs ADMIL, 256 & $-$0.002 & [$-$0.019, 0.013] & 6/10 & 1.000 & 1.000 \\
vs EAGLE, 256 & +0.005 & [$-$0.007, 0.019] & 7/10 & 1.000 & 1.000 \\
vs ZoomMIL, 16 & +0.002 & [$-$0.015, 0.020] & 7/10 & 1.000 & 1.000 \\
vs random, 4 & \textbf{+0.077} & [0.059, 0.095] & 10/10 & 0.016 & 0.031 \\
vs oracle top-$k$, 4 & +0.017 & [$-$0.007, 0.042] & 5/10 & 1.000 & 1.000 \\
vs ATS, 4 & \textbf{+0.043} & [0.028, 0.059] & 9/10 & 0.016 & 0.055 \\
vs ADMIL, 4 & $-$0.005 & [$-$0.022, 0.011] & 3/10 & 1.000 & 1.000 \\
vs EAGLE, 4 & \textbf{$-$0.025} & [$-$0.040, $-$0.008] & 3/10 & 0.016 & 1.000 \\
\bottomrule
\end{tabular}
}
\end{table}
\begin{table}[p]
  \centering
  \setlength{\tabcolsep}{4pt}
  \caption{Paired tests on UBC-OCEAN and Pancan, as in \tableref{tab:tests}. The AUROC of UBC-OCEAN is the macro average of the one-vs-rest AUROCs.}
  \label{tab:tests_more}
  \fitwidth{\begin{tabular}{lrcrrr}
\toprule
Ixtli \ldots & \begin{tabular}[b]{@{}c@{}}$\Delta$\\AUROC\end{tabular} & \begin{tabular}[b]{@{}c@{}}95\%\\interval\end{tabular} & Folds & \begin{tabular}[b]{@{}c@{}}$p$\\bootstrap\end{tabular} & \begin{tabular}[b]{@{}c@{}}$p$\\Wilcoxon\end{tabular} \\
\midrule
\addlinespace
\multicolumn{6}{l}{\textit{UBC-OCEAN}} \\
vs full bag (ABMIL), 256 & +0.010 & [0.002, 0.021] & 7/10 & 0.108 & 0.527 \\
vs full bag (CLAM-SB), 256 & +0.005 & [0.000, 0.012] & 8/10 & 0.220 & 0.516 \\
vs random, 256 & \textbf{+0.020} & [0.011, 0.029] & 10/10 & 0.016 & 0.031 \\
vs oracle top-$k$, 256 & +0.010 & [0.002, 0.020] & 8/10 & 0.084 & 0.516 \\
vs ATS, 256 & \textbf{+0.014} & [0.006, 0.022] & 8/10 & 0.016 & 0.107 \\
vs ZoomMIL, 256 & +0.005 & [$-$0.002, 0.011] & 5/10 & 0.340 & 1.000 \\
vs HDMIL & \textbf{+0.013} & [0.005, 0.023] & 8/10 & 0.018 & 0.516 \\
vs HDMIL top-$k$, 256 & +0.011 & [0.003, 0.020] & 9/10 & 0.080 & 0.176 \\
vs ADMIL, 256 & \textbf{+0.011} & [0.004, 0.018] & 9/10 & 0.016 & 0.051 \\
vs EAGLE, 256 & \textbf{+0.030} & [0.020, 0.041] & 10/10 & 0.016 & 0.031 \\
vs ZoomMIL, 16 & +0.004 & [$-$0.007, 0.016] & 6/10 & 0.518 & 1.000 \\
vs random, 4 & \textbf{+0.074} & [0.060, 0.089] & 10/10 & 0.016 & 0.031 \\
vs oracle top-$k$, 4 & +0.014 & [0.001, 0.027] & 6/10 & 0.220 & 1.000 \\
vs ATS, 4 & \textbf{+0.028} & [0.020, 0.037] & 9/10 & 0.016 & 0.051 \\
vs ADMIL, 4 & +0.015 & [0.001, 0.031] & 5/10 & 0.220 & 1.000 \\
vs EAGLE, 4 & \textbf{+0.023} & [0.009, 0.038] & 8/10 & 0.016 & 0.137 \\
\addlinespace
\multicolumn{6}{l}{\textit{Pancan classical vs basal-like}} \\
vs full bag (ABMIL), 256 & +0.020 & [$-$0.027, 0.071] & 6/10 & 1.000 & 1.000 \\
vs full bag (CLAM-SB), 256 & +0.015 & [$-$0.029, 0.064] & 8/10 & 1.000 & 1.000 \\
vs random, 256 & +0.020 & [$-$0.026, 0.071] & 6/10 & 1.000 & 1.000 \\
vs oracle top-$k$, 256 & +0.017 & [$-$0.029, 0.068] & 6/10 & 1.000 & 1.000 \\
vs ATS, 256 & +0.049 & [$-$0.010, 0.114] & 7/10 & 1.000 & 1.000 \\
vs ZoomMIL, 256 & +0.024 & [$-$0.037, 0.084] & 5/10 & 1.000 & 1.000 \\
vs HDMIL & +0.055 & [$-$0.020, 0.135] & 6/10 & 1.000 & 1.000 \\
vs HDMIL top-$k$, 256 & +0.056 & [$-$0.014, 0.136] & 6/10 & 1.000 & 1.000 \\
vs ADMIL, 256 & +0.024 & [$-$0.020, 0.071] & 6/10 & 1.000 & 1.000 \\
vs EAGLE, 256 & +0.015 & [$-$0.018, 0.053] & 7/10 & 1.000 & 1.000 \\
vs random, 4 & +0.029 & [$-$0.011, 0.073] & 8/10 & 1.000 & 1.000 \\
vs oracle top-$k$, 4 & +0.000 & [$-$0.055, 0.055] & 3/10 & 1.000 & 1.000 \\
vs ATS, 4 & +0.058 & [0.010, 0.112] & 10/10 & 0.360 & 0.029 \\
vs ADMIL, 4 & +0.041 & [$-$0.015, 0.100] & 5/10 & 1.000 & 1.000 \\
vs EAGLE, 4 & +0.009 & [$-$0.051, 0.062] & 5/10 & 1.000 & 1.000 \\
\bottomrule
\end{tabular}
}
\end{table}
\begin{table}[p]
  \centering
  \setlength{\tabcolsep}{4pt}
  \caption{Paired tests on TCGA-RCC and CAMELYON17, as in \tableref{tab:tests}. The AUROC of TCGA-RCC is the macro average of the one-vs-rest AUROCs.}
  \label{tab:tests_rest}
  \fitwidth{\begin{tabular}{lrcrrr}
\toprule
Ixtli \ldots & \begin{tabular}[b]{@{}c@{}}$\Delta$\\AUROC\end{tabular} & \begin{tabular}[b]{@{}c@{}}95\%\\interval\end{tabular} & Folds & \begin{tabular}[b]{@{}c@{}}$p$\\bootstrap\end{tabular} & \begin{tabular}[b]{@{}c@{}}$p$\\Wilcoxon\end{tabular} \\
\midrule
\addlinespace
\multicolumn{6}{l}{\textit{TCGA-RCC}} \\
vs full bag (ABMIL), 256 & +0.003 & [$-$0.001, 0.007] & 8/10 & 0.890 & 0.967 \\
vs full bag (CLAM-SB), 256 & +0.001 & [$-$0.003, 0.005] & 5/10 & 1.000 & 1.000 \\
vs random, 256 & +0.004 & [0.000, 0.008] & 8/10 & 0.182 & 0.588 \\
vs oracle top-$k$, 256 & \textbf{+0.008} & [0.003, 0.013] & 9/10 & 0.044 & 0.234 \\
vs ATS, 256 & \textbf{+0.009} & [0.003, 0.016] & 7/10 & 0.044 & 0.588 \\
vs ZoomMIL, 256 & $-$0.004 & [$-$0.008, 0.000] & 2/10 & 0.182 & 0.246 \\
vs HDMIL & +0.001 & [$-$0.004, 0.005] & 4/10 & 1.000 & 1.000 \\
vs HDMIL top-$k$, 256 & +0.008 & [0.002, 0.014] & 8/10 & 0.072 & 0.516 \\
vs ADMIL, 256 & +0.003 & [$-$0.002, 0.008] & 6/10 & 0.992 & 1.000 \\
vs EAGLE, 256 & \textbf{+0.010} & [0.004, 0.016] & 8/10 & 0.016 & 0.234 \\
vs ZoomMIL, 16 & $-$0.005 & [$-$0.009, $-$0.001] & 2/10 & 0.072 & 0.178 \\
vs random, 4 & \textbf{+0.033} & [0.026, 0.040] & 9/10 & 0.016 & 0.059 \\
vs oracle top-$k$, 4 & \textbf{+0.034} & [0.025, 0.045] & 9/10 & 0.016 & 0.234 \\
vs ATS, 4 & \textbf{+0.025} & [0.019, 0.033] & 10/10 & 0.016 & 0.031 \\
vs ADMIL, 4 & +0.001 & [$-$0.005, 0.008] & 4/10 & 1.000 & 1.000 \\
vs EAGLE, 4 & \textbf{+0.025} & [0.015, 0.035] & 9/10 & 0.016 & 0.059 \\
\addlinespace
\multicolumn{6}{l}{\textit{CAMELYON17}} \\
vs full bag (ABMIL), 256 & \textbf{$-$0.070} & [$-$0.100, $-$0.041] & 0/10 & 0.016 & 0.031 \\
vs full bag (CLAM-SB), 256 & \textbf{$-$0.059} & [$-$0.094, $-$0.024] & 0/10 & 0.016 & 0.031 \\
vs random, 256 & \textbf{+0.071} & [0.034, 0.104] & 9/10 & 0.016 & 0.031 \\
vs oracle top-$k$, 256 & \textbf{$-$0.068} & [$-$0.098, $-$0.039] & 0/10 & 0.016 & 0.031 \\
vs ATS, 256 & \textbf{+0.101} & [0.057, 0.145] & 10/10 & 0.016 & 0.031 \\
vs ZoomMIL, 256 & $-$0.041 & [$-$0.075, $-$0.006] & 1/10 & 0.100 & 0.041 \\
vs HDMIL & $-$0.046 & [$-$0.082, $-$0.011] & 1/10 & 0.072 & 0.039 \\
vs HDMIL top-$k$, 256 & \textbf{+0.076} & [0.024, 0.136] & 9/10 & 0.042 & 0.031 \\
vs ADMIL, 256 & $-$0.031 & [$-$0.061, 0.001] & 1/10 & 0.120 & 0.168 \\
vs EAGLE, 256 & +0.047 & [0.004, 0.088] & 10/10 & 0.100 & 0.031 \\
vs ZoomMIL, 16 & \textbf{$-$0.142} & [$-$0.194, $-$0.095] & 0/10 & 0.016 & 0.031 \\
vs random, 4 & +0.078 & [0.013, 0.137] & 10/10 & 0.100 & 0.031 \\
vs oracle top-$k$, 4 & \textbf{$-$0.256} & [$-$0.311, $-$0.203] & 0/10 & 0.016 & 0.031 \\
vs ATS, 4 & $-$0.022 & [$-$0.068, 0.024] & 5/10 & 0.386 & 0.846 \\
vs ADMIL, 4 & \textbf{$-$0.208} & [$-$0.268, $-$0.143] & 0/10 & 0.016 & 0.031 \\
vs EAGLE, 4 & \textbf{$-$0.181} & [$-$0.236, $-$0.126] & 0/10 & 0.016 & 0.031 \\
\bottomrule
\end{tabular}
}
\end{table}
\afterpage{\clearpage}

\begin{figure}[t]
  \centering
  \figpdf[\textwidth]{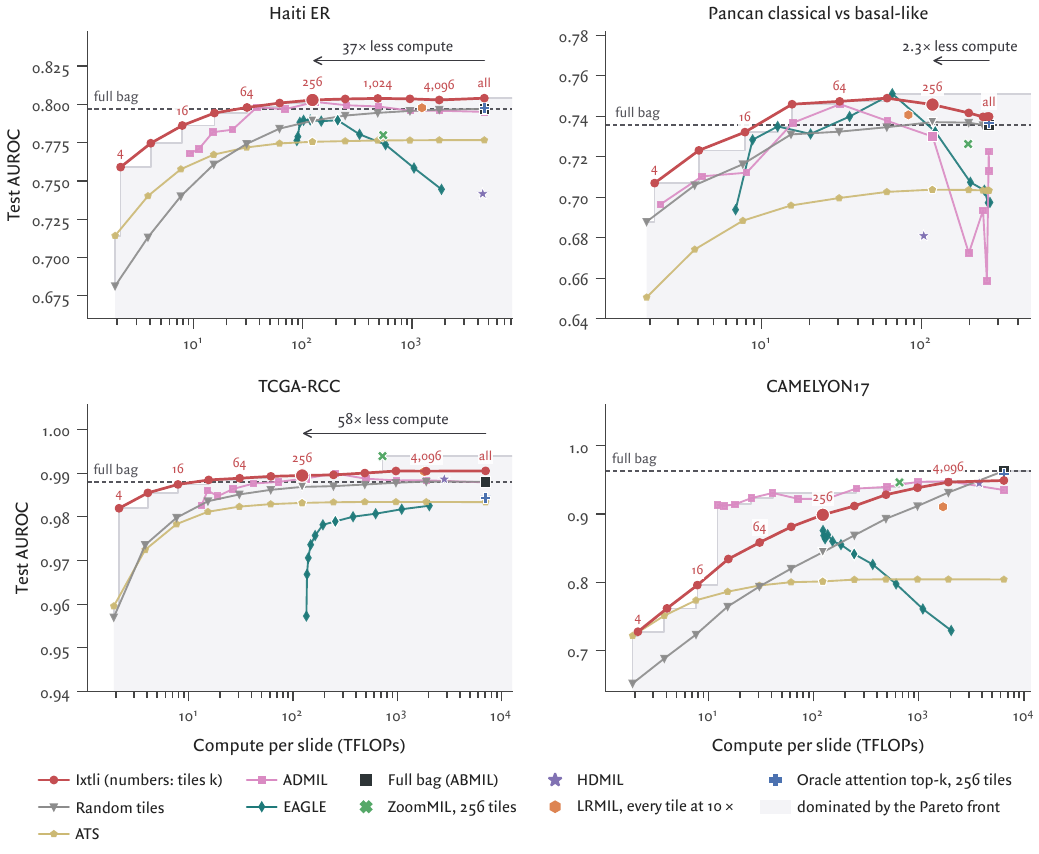}
  \caption{\textbf{Test AUROC against inference compute per slide on the other four datasets}, as in \figureref{fig:pareto}: mean over ten folds, one marker per tile budget, the number of tiles written on Ixtli's markers and a larger marker at 256 tiles.
  The arrow gives the ratio of the compute of the full bag to that of Ixtli at 256 tiles, where the two are within 0.01 AUROC.}
  \label{fig:pareto_others}
\end{figure}

\paragraph{Tile budget.}
\label{sec:supp_budget}
The budget that a task needs is well below 256 tiles on five of the six datasets.
\tableref{tab:smallest_k} gives, for Ixtli and for random tiles given to the full-bag model, the smallest budget whose mean AUROC over the folds reaches 95\%, 99\% and 100\% of that of the full bag.
It also gives the smallest budget from which the selection is not significantly below the full bag, that is, from which the 95\% interval of the paired difference, computed as in \tableref{tab:tests} and without adjustment over the budgets, reaches zero at that budget and at every larger one.
These tests use the predictions behind the curves of \figureref{fig:pareto,fig:pareto_others}, and no model is trained or evaluated again.
On the five datasets other than CAMELYON17, Ixtli was not significantly below the full bag from 4 to 16 tiles on, and its mean AUROC reached that of the full bag with 16 to 128 tiles.
Random tiles needed 32 to 4{,}096 tiles to come within the interval and, on Haiti ER, stayed significantly below the full bag at every budget.
We therefore report the main comparison at 256 tiles, twice the largest budget at which Ixtli first reached the full bag, as one conservative budget for every task.
On CAMELYON17, Ixtli was significantly below the full bag up to 2{,}048 tiles, and its mean AUROC stayed below at every budget (\sectionref{sec:camelyon}).
\begin{table}[t]
  \centering
  \setlength{\tabcolsep}{5pt}
  \caption{\textbf{Tile budget that each dataset needs.} Mean number of tiles of a slide and, for Ixtli and for random tiles given to the full-bag model, the smallest budget whose mean AUROC over the folds reaches 95\%, 99\% and 100\% of that of the full bag, and the smallest budget from which the selection is not significantly below the full bag (n.s.). A dash: not reached at any budget, nor with every tile.}
  \label{tab:smallest_k}
  \fitwidth{\begin{tabular}{lrrrrrrrrr}
\toprule
 & \begin{tabular}[b]{@{}c@{}}Tiles\\per slide\end{tabular} & \multicolumn{4}{c}{Ixtli} & \multicolumn{4}{c}{Random tiles} \\
\cmidrule(lr){3-6} \cmidrule(lr){7-10}
Dataset &  & 95\,\% & 99\,\% & 100\,\% & n.s. & 95\,\% & 99\,\% & 100\,\% & n.s. \\
\midrule
TCGA-BRCA ER & 14{,}784 & 4 & 16 & 128 & 16 & 32 & 256 & all & 1{,}024 \\
Haiti ER & 9{,}591 & 4 & 32 & 64 & 16 & 32 & 256 & all & all \\
UBC-OCEAN & 11{,}766 & 4 & 8 & 16 & 8 & 8 & 256 & all & 1{,}024 \\
Pancan & 553 & 4 & 16 & 32 & 4 & 8 & 32 & 256 & 32 \\
TCGA-RCC & 14{,}749 & 4 & 4 & 32 & 8 & 4 & 16 & 4{,}096 & 4{,}096 \\
CAMELYON17 & 13{,}479 & 1{,}024 & -- & -- & 4{,}096 & 4{,}096 & all & all & all \\
\bottomrule
\end{tabular}
}
\end{table}

\paragraph{The other four datasets.}
\figureref{fig:pareto_others} repeats \figureref{fig:pareto} on the four datasets that the main text does not show.
On UBC-OCEAN and TCGA-RCC, Ixtli at 256 tiles was at or above the full bag with 46 and 58 times less compute, and it was above random tiles and ATS at every budget.
On Pancan, a slide holds 553 tiles on average, so 256 tiles are 46\% of a slide, the compute fell 2.3-fold, and the budgets above 512 tiles encode nearly every tile.
On CAMELYON17, Ixtli stayed below the full bag at every budget (\sectionref{sec:camelyon}), and ZoomMIL, HDMIL, ADMIL and LRMIL, four of the five methods that process every tile at some magnification, were above it at 256 tiles.

\paragraph{Encoders.}
The choice of encoder does not change the result.
\tableref{tab:encoders} repeats the comparison of the full bag, Ixtli and random tiles with CONCH v1.5, Virchow2 and H-optimus-0 on five datasets.
With each encoder, Ixtli at 256 tiles stays within 0.009 of the full bag on the four main datasets (TCGA-BRCA ER, Haiti ER, UBC-OCEAN and TCGA-RCC), and so do random tiles.
At 4 tiles Ixtli is above random tiles with every encoder on every dataset, by 0.010 to 0.085 and on at least 8 of the ten folds (paired Wilcoxon test over the folds, Holm-adjusted over the three encoders of each dataset, $p \le 0.008$ on the four main datasets and $p \le 0.02$ on CAMELYON17).
The margin narrows with the stronger encoders, so the selector matters most at the smallest budgets.
On CAMELYON17 the gap to the full bag at 256 tiles is 0.06 to 0.09 with every encoder.
The encoder sets the cost of each tile and Ixtli the number of tiles, so a cheaper encoder lowers the encoding cost of the full bag and of Ixtli by the same factor.
Per tile, Virchow2 costs 0.69 times the FLOPs of CONCH v1.5 and H-optimus-0 1.24 times (592 against 478 GFLOPs).
\begin{table}[t]
  \centering
  \setlength{\tabcolsep}{3pt}
  \caption{Three tile encoders on five datasets. Test AUROC of the full bag, of Ixtli at 256 and at 4 tiles and of random tiles at 256 and at 4, mean $\pm$ standard deviation over ten folds.}
  \label{tab:encoders}
  \fitwidth{\begin{tabular}{lccccc}
\toprule
Encoder & \begin{tabular}[b]{@{}c@{}}Full bag\\(ABMIL)\end{tabular} & \begin{tabular}[b]{@{}c@{}}Ixtli\\$k = 256$\end{tabular} & \begin{tabular}[b]{@{}c@{}}Ixtli\\$k = 4$\end{tabular} & \begin{tabular}[b]{@{}c@{}}Random tiles\\$k = 256$\end{tabular} & \begin{tabular}[b]{@{}c@{}}Random tiles\\$k = 4$\end{tabular} \\
\midrule
\addlinespace
\multicolumn{6}{l}{\textit{TCGA-BRCA ER}} \\
CONCH v1.5 & 0.900 $\pm$ 0.044 & 0.901 $\pm$ 0.039 & 0.871 $\pm$ 0.039 & 0.895 $\pm$ 0.047 & 0.785 $\pm$ 0.042 \\
Virchow2 & 0.917 $\pm$ 0.030 & 0.913 $\pm$ 0.030 & 0.895 $\pm$ 0.031 & 0.916 $\pm$ 0.030 & 0.842 $\pm$ 0.033 \\
H-optimus-0 & 0.921 $\pm$ 0.033 & 0.928 $\pm$ 0.023 & 0.911 $\pm$ 0.024 & 0.918 $\pm$ 0.034 & 0.857 $\pm$ 0.039 \\
\addlinespace
\multicolumn{6}{l}{\textit{Haiti ER}} \\
CONCH v1.5 & 0.797 $\pm$ 0.041 & 0.803 $\pm$ 0.050 & 0.759 $\pm$ 0.049 & 0.789 $\pm$ 0.042 & 0.681 $\pm$ 0.040 \\
Virchow2 & 0.817 $\pm$ 0.042 & 0.819 $\pm$ 0.047 & 0.787 $\pm$ 0.051 & 0.811 $\pm$ 0.043 & 0.715 $\pm$ 0.055 \\
H-optimus-0 & 0.840 $\pm$ 0.044 & 0.833 $\pm$ 0.051 & 0.802 $\pm$ 0.049 & 0.832 $\pm$ 0.046 & 0.735 $\pm$ 0.046 \\
\addlinespace
\multicolumn{6}{l}{\textit{UBC-OCEAN}} \\
CONCH v1.5 & 0.969 $\pm$ 0.014 & 0.976 $\pm$ 0.009 & 0.951 $\pm$ 0.009 & 0.963 $\pm$ 0.018 & 0.894 $\pm$ 0.033 \\
Virchow2 & 0.970 $\pm$ 0.016 & 0.979 $\pm$ 0.010 & 0.964 $\pm$ 0.011 & 0.969 $\pm$ 0.016 & 0.934 $\pm$ 0.020 \\
H-optimus-0 & 0.977 $\pm$ 0.009 & 0.980 $\pm$ 0.010 & 0.968 $\pm$ 0.011 & 0.976 $\pm$ 0.009 & 0.943 $\pm$ 0.010 \\
\addlinespace
\multicolumn{6}{l}{\textit{TCGA-RCC}} \\
CONCH v1.5 & 0.988 $\pm$ 0.008 & 0.989 $\pm$ 0.006 & 0.982 $\pm$ 0.006 & 0.987 $\pm$ 0.008 & 0.957 $\pm$ 0.019 \\
Virchow2 & 0.991 $\pm$ 0.004 & 0.992 $\pm$ 0.004 & 0.989 $\pm$ 0.004 & 0.991 $\pm$ 0.004 & 0.979 $\pm$ 0.007 \\
H-optimus-0 & 0.991 $\pm$ 0.003 & 0.992 $\pm$ 0.004 & 0.989 $\pm$ 0.003 & 0.991 $\pm$ 0.003 & 0.977 $\pm$ 0.007 \\
\addlinespace
\multicolumn{6}{l}{\textit{CAMELYON17}} \\
CONCH v1.5 & 0.963 $\pm$ 0.032 & 0.899 $\pm$ 0.057 & 0.728 $\pm$ 0.080 & 0.844 $\pm$ 0.070 & 0.652 $\pm$ 0.090 \\
Virchow2 & 0.964 $\pm$ 0.038 & 0.905 $\pm$ 0.051 & 0.717 $\pm$ 0.075 & 0.856 $\pm$ 0.063 & 0.651 $\pm$ 0.080 \\
H-optimus-0 & 0.966 $\pm$ 0.024 & 0.874 $\pm$ 0.069 & 0.704 $\pm$ 0.080 & 0.842 $\pm$ 0.072 & 0.644 $\pm$ 0.098 \\
\bottomrule
\end{tabular}
}
\end{table}

\paragraph{Ablations.}
The components of Ixtli matter at 4 tiles and little at 256.
\tableref{tab:ablation_training} varies the selector, the alignment loss, the branches and the relaxation on TCGA-BRCA ER around a reference trained with the ABMIL head at $T = 1$, and \tableref{tab:ablation} the sampling, the largest training budget, the thumbnail and the head.
Every variant is within 0.011 AUROC of the reference at 256 tiles.
At 4 tiles, random tiles in place of the selector cost 0.052, removing the alignment loss 0.025, and training one branch instead of three 0.014 to 0.024.
The top-$k$ at test is 0.016 below sampling, and $T = 2$ is 0.012 below.
The form of the relaxation, the largest training budget and the resolution of the thumbnail move the AUROC by less than 0.01 at both budgets, the Sinkhorn iterations give the AUROC of the closed form within 0.004, and the straight-through estimator is 0.006 to 0.008 below it.
The heads differ by at most 0.003, except ACMIL, which is 0.006 below at 256 tiles and 0.024 below at 4.
\begin{table}[t]
  \centering
  \setlength{\tabcolsep}{4pt}
  \caption{Ablations of the training of Ixtli on TCGA-BRCA ER. Test AUROC at 256 and at 4 tiles, mean over ten folds, and the difference to the reference, the first row. A check mark keeps the setting of the reference, given under the name of each setting, and a cell names the setting that replaces it.}
  \label{tab:ablation_training}
  \fitwidth{\begin{tabular}{cccccccc}
\toprule
Selector & $\lambda$ & Branches & Relaxation & \multicolumn{2}{c}{256 tiles} & \multicolumn{2}{c}{4 tiles} \\
\cmidrule(lr){5-6} \cmidrule(lr){7-8}
trained & 1 & three, whole bag & closed form & AUROC & $\Delta$ & AUROC & $\Delta$ \\
\midrule
$\checkmark$ & $\checkmark$ & $\checkmark$ & $\checkmark$ & 0.902 &  & 0.863 &  \\
\midrule
none & $\checkmark$ & $\checkmark$ & $\checkmark$ & 0.890 & $-$0.011 & 0.810 & $-$0.052 \\
$\checkmark$ & 0 & $\checkmark$ & $\checkmark$ & 0.898 & $-$0.004 & 0.838 & $-$0.025 \\
$\checkmark$ & 0.3 & $\checkmark$ & $\checkmark$ & 0.896 & $-$0.005 & 0.858 & $-$0.005 \\
$\checkmark$ & 3 & $\checkmark$ & $\checkmark$ & 0.900 & $-$0.001 & 0.860 & $-$0.002 \\
$\checkmark$ & $\checkmark$ & one, $k = 64$ & $\checkmark$ & 0.903 & +0.002 & 0.838 & $-$0.024 \\
$\checkmark$ & $\checkmark$ & one, sampled $k$ & $\checkmark$ & 0.897 & $-$0.004 & 0.848 & $-$0.014 \\
$\checkmark$ & $\checkmark$ & top $= k_{\max}$ & $\checkmark$ & 0.896 & $-$0.006 & 0.852 & $-$0.010 \\
$\checkmark$ & $\checkmark$ & $\checkmark$ & Sinkhorn & 0.899 & $-$0.002 & 0.859 & $-$0.004 \\
$\checkmark$ & $\checkmark$ & $\checkmark$ & straight-through & 0.896 & $-$0.006 & 0.855 & $-$0.008 \\
$\checkmark$ & $\checkmark$ & $\checkmark$ & $\tau = 0.1$ & 0.899 & $-$0.002 & 0.862 & $-$0.001 \\
$\checkmark$ & $\checkmark$ & $\checkmark$ & $\tau = 1.0$ & 0.901 & +0.000 & 0.856 & $-$0.007 \\
\bottomrule
\end{tabular}
}
\end{table}
\begin{table}[t]
  \centering
  \setlength{\tabcolsep}{4pt}
  \caption{Ablations of the sampling, the budget, the thumbnail and the head of Ixtli on TCGA-BRCA ER, as in \tableref{tab:ablation_training}, with the same reference. Post hoc selector: the selector of our earlier work~\citep{pulidoarias2026thumbnail}, a U-Net trained after the full-bag ABMIL, frozen, to fit its attention, with the top $k$ tiles of its map at test.}
  \label{tab:ablation}
  \fitwidth{\begin{tabular}{cccccccc}
\toprule
Sampling at test & $k_{\max}$ & Thumbnail & Head & \multicolumn{2}{c}{256 tiles} & \multicolumn{2}{c}{4 tiles} \\
\cmidrule(lr){5-6} \cmidrule(lr){7-8}
$T = 1$ & 64 & 1024 px & ABMIL & AUROC & $\Delta$ & AUROC & $\Delta$ \\
\midrule
$\checkmark$ & $\checkmark$ & $\checkmark$ & $\checkmark$ & 0.902 &  & 0.863 &  \\
\midrule
top-$k$ & $\checkmark$ & $\checkmark$ & $\checkmark$ & 0.895 & $-$0.006 & 0.847 & $-$0.016 \\
$T = 0.5$ & $\checkmark$ & $\checkmark$ & $\checkmark$ & 0.901 & $-$0.001 & 0.871 & +0.008 \\
$T = 2$ & $\checkmark$ & $\checkmark$ & $\checkmark$ & 0.900 & $-$0.002 & 0.850 & $-$0.012 \\
$\checkmark$ & 16 & $\checkmark$ & $\checkmark$ & 0.895 & $-$0.007 & 0.858 & $-$0.005 \\
$\checkmark$ & 256 & $\checkmark$ & $\checkmark$ & 0.900 & $-$0.001 & 0.862 & +0.000 \\
$\checkmark$ & $\checkmark$ & 512 px & $\checkmark$ & 0.897 & $-$0.005 & 0.857 & $-$0.005 \\
$\checkmark$ & $\checkmark$ & 2048 px & $\checkmark$ & 0.904 & +0.002 & 0.867 & +0.005 \\
$\checkmark$ & $\checkmark$ & $\checkmark$ & CLAM-SB & 0.904 & +0.002 & 0.865 & +0.002 \\
$\checkmark$ & $\checkmark$ & $\checkmark$ & CLAM-MB & 0.901 & +0.000 & 0.863 & +0.000 \\
$\checkmark$ & $\checkmark$ & $\checkmark$ & DSMIL & 0.899 & $-$0.003 & 0.860 & $-$0.003 \\
$\checkmark$ & $\checkmark$ & $\checkmark$ & ACMIL & 0.896 & $-$0.006 & 0.839 & $-$0.024 \\
\midrule
\multicolumn{4}{c}{Post hoc selector, frozen ABMIL, top-$k$} & 0.891 & $-$0.010 & 0.841 & $-$0.021 \\
\bottomrule
\end{tabular}
}
\end{table}

\paragraph{Ablations on five datasets.}
The ablations hold on the five datasets where they were run.
\tableref{tab:ablation_star} repeats the main ablations on five datasets.
At 4 tiles each removal lowers the AUROC on every dataset, by 0.018 to 0.063 without the selector, 0.014 to 0.025 without the alignment loss, 0.010 to 0.035 with one branch instead of three, and 0.005 to 0.024 with the whole-bag branch replaced by 64 tiles.
The top-$k$ at test is below sampling on four datasets and 0.002 above it on Haiti ER.
At 256 tiles the differences stay within 0.012 on the four main datasets and within 0.032 on CAMELYON17.
$T = 0.5$, the default, is at or above the reference at 4 tiles on every dataset, within 0.002 of it at 256 tiles on the four main datasets, and 0.019 above it on CAMELYON17.
\begin{table}[t]
  \centering
  \caption{The main ablations on five datasets. Test AUROC at 256 and at 4 tiles, mean over ten folds; the reference uses $T = 1$, and bold marks the highest value of each column at each budget.}
  \label{tab:ablation_star}
  \fitwidth{\begin{tabular}{lccccc}
\toprule
Variant & \begin{tabular}[b]{@{}c@{}}TCGA-\\BRCA ER\end{tabular} & \begin{tabular}[b]{@{}c@{}}Haiti\\ER\end{tabular} & \begin{tabular}[b]{@{}c@{}}UBC-\\OCEAN\end{tabular} & \begin{tabular}[b]{@{}c@{}}TCGA-\\RCC\end{tabular} & \begin{tabular}[b]{@{}c@{}}CAME-\\LYON17\end{tabular} \\
\midrule
\addlinespace
\multicolumn{6}{l}{\textit{256 tiles}} \\
Reference ($T = 1$) & 0.902 & 0.802 & 0.975 & 0.991 & 0.880 \\
$T = 0.5$ (Ixtli) & 0.901 & 0.803 & \textbf{0.976} & 0.989 & 0.899 \\
No selector (random tiles) & 0.890 & 0.795 & 0.972 & 0.991 & 0.848 \\
No alignment ($\lambda = 0$) & 0.898 & 0.803 & 0.972 & 0.989 & 0.851 \\
One branch, $k = 64$ & \textbf{0.903} & 0.801 & 0.971 & 0.991 & 0.852 \\
One branch, sampled $k$ & 0.897 & 0.794 & 0.973 & 0.990 & 0.857 \\
Top branch, 64 tiles & 0.896 & \textbf{0.804} & 0.973 & \textbf{0.991} & 0.873 \\
Top-$k$ at test & 0.895 & 0.798 & 0.975 & 0.988 & \textbf{0.908} \\
\addlinespace
\multicolumn{6}{l}{\textit{4 tiles}} \\
Reference ($T = 1$) & 0.863 & 0.744 & 0.947 & 0.982 & 0.710 \\
$T = 0.5$ (Ixtli) & \textbf{0.871} & \textbf{0.759} & \textbf{0.951} & \textbf{0.982} & \textbf{0.728} \\
No selector (random tiles) & 0.810 & 0.687 & 0.925 & 0.964 & 0.647 \\
No alignment ($\lambda = 0$) & 0.838 & 0.725 & 0.933 & 0.965 & 0.684 \\
One branch, $k = 64$ & 0.838 & 0.717 & 0.928 & 0.964 & 0.675 \\
One branch, sampled $k$ & 0.848 & 0.720 & 0.937 & 0.967 & 0.691 \\
Top branch, 64 tiles & 0.852 & 0.735 & 0.942 & 0.969 & 0.686 \\
Top-$k$ at test & 0.847 & 0.746 & 0.946 & 0.970 & 0.707 \\
\bottomrule
\end{tabular}
}
\end{table}

\paragraph{Variance between samples.}
\label{sec:supp_draws}
The prediction of Ixtli depends on the $k$ tiles sampled, and at 256 tiles the dependence is small.
Each point of the curves of \figureref{fig:pareto,fig:pareto_others} classifies every slide from one sample, and its AUROC is the mean over 30 samples.
Over the 30 samples per slide on TCGA-BRCA ER, the standard deviation of the probability of the true class is 0.013 at 256 tiles and 0.105 at 4.
The predicted class changes in at least one of the 30 samples for 4.9\% of the slides at 256 tiles and 42\% at 4, and 1.0\% of the samples at 256 tiles disagree with the majority decision of their slide, 7\% at 4.
The AUROC of a single sample varies by 0.004 over the samples at 256 tiles and by 0.022 at 4, against 0.039 over the folds.
On Haiti ER the standard deviation of the probability is 0.015 and 0.118, the slides that change class 9.2\% and 65\%, the samples that disagree 1.7\% and 13\%, and the spread of the AUROC 0.002 and 0.016, against 0.050 over the folds.
Averaging the probabilities of $m$ samples, which reads $mk$ tiles, changes the AUROC at 256 tiles by less than 0.001, and eight samples give 0.901 on TCGA-BRCA ER and 0.804 on Haiti ER.
At 4 tiles, eight samples give 0.900 on TCGA-BRCA ER and 0.791 on Haiti ER, where one sample of 32 tiles gives 0.895 and 0.794.
Averaging samples therefore gains nothing at 256 tiles, and at 4 tiles it gains about what one sample of as many tiles would.

\begin{figure}[t]
  \centering
  \figpdf[\textwidth]{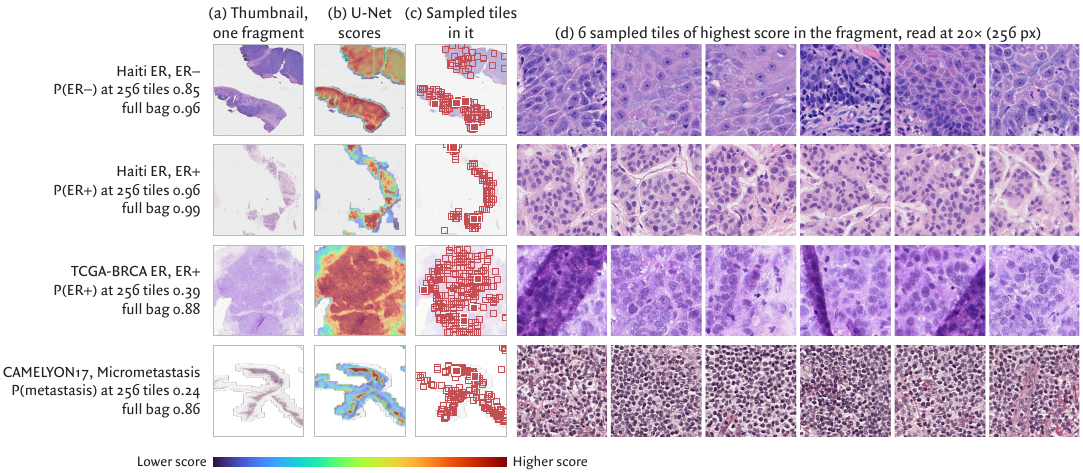}
  \caption{\textbf{Score maps and sampled tiles} on four test slides of fold 0.
  For each slide, on the tissue fragment that holds most of the 256 sampled tiles: the thumbnail, the score map of the U-Net, the sampled tiles and the six of highest score read at $20\times$.
  The numbers are the probability of the true class at 256 tiles, mean over 30 samples, and with every tile.
  On the CAMELYON17 slide, Ixtli misses the micrometastasis.}
  \label{fig:qualitative}
\end{figure}

\paragraph{Score maps.}
The score maps show where the selector looks.
\figureref{fig:qualitative} shows the score map of the U-Net and the tiles sampled on four test slides of fold 0.
Two are the slides of Haiti ER that Ixtli classifies with the highest probability at 256 tiles, one ER-negative and one ER-positive, both also correct with the full bag.
The other two, a TCGA-BRCA ER slide and a CAMELYON17 slide with a micrometastasis (\sectionref{sec:camelyon}), are those that Ixtli misclassifies with the largest gap to the full bag, which classifies them correctly.
On the four slides the scores follow the tumor, and the sample spreads over it instead of piling on its maximum.

\paragraph{Tissue of the chosen tiles.}
The selector picks tumor over stroma.
BCSS~\cite{amgad2019bcss} labels every pixel of one region of interest on 151 TCGA-BRCA slides, delineated by 25 annotators from senior pathologists to medical students and curated with the feedback of the senior pathologists, and 148 of these slides are in TCGA-BRCA ER.
We give each $20\times$ tile wholly inside a region the class group that covers at least half of it, tumor, stroma, inflammatory infiltrate, necrosis or other, and read each slide with the models of the fold where it is a test slide.
\tableref{tab:bcss} gives the composition of the chosen tiles that fall in the regions, averaged over 30 samples per slide for Ixtli and as the expected count for random tiles; the rest of the tiles are inflammatory infiltrate, necrosis and other tissue.
Random tiles have a tumor share of 0.50, the composition of the regions averaged over the slides.
At 4, 64 and 256 tiles, the tumor share of the tiles Ixtli samples there is 0.64, which is 3.4 to 3.9 times as many tumor tiles as random tiles hold (3.4 [2.7, 4.4] at 256 tiles), and its stroma share is 0.19 to 0.20 against 0.34.
The oracle attention top-$k$, which reads every tile at $20\times$, has a tumor share of 0.69 to 0.74 at these budgets.
At 4{,}096 tiles, near the number of tiles of a slide, both tend to the composition of the regions, with tumor shares of 0.53 and 0.58.
A region covers a small part of its slide, so few chosen tiles fall in it at small $k$ and the intervals there are wide.
From the thumbnail alone, Ixtli chooses more tumor and less stroma than random tiles at every budget.
\begin{table}[!t]
  \centering
  \setlength{\tabcolsep}{4pt}
  \caption{\textbf{Tissue of the chosen tiles} on the 148 TCGA-BRCA ER slides annotated in BCSS~\cite{amgad2019bcss}: the share of tumor and of stroma among the chosen tiles in the annotated regions, the tumor tiles chosen over those of as many random tiles, and the chosen tiles in the regions summed over the slides, with 95\% slide-bootstrap intervals.}
  \label{tab:bcss}
  \fitwidth{\begin{tabular}{lcccc}
\toprule
Method & \multicolumn{2}{c}{Share of the chosen tiles} & Tumor tiles & Tiles \\
\cmidrule(lr){2-3}
 & Tumor & Stroma & over random & in regions \\
\midrule
\addlinespace
\multicolumn{5}{l}{\textit{$k = 4$}} \\
Random tiles & 0.50 [0.43, 0.57] & 0.34 [0.27, 0.41] & 1.0 & 3 \\
Oracle attention top-$k$ & 0.69 [0.33, 1.00] & 0.08 [0.00, 0.22] & 5.9 [2.2, 11.3] & 13 \\
Ixtli & 0.64 [0.56, 0.72] & 0.20 [0.14, 0.28] & 3.9 [2.8, 5.5] & 9 \\
\addlinespace
\multicolumn{5}{l}{\textit{$k = 64$}} \\
Random tiles & 0.50 [0.43, 0.57] & 0.34 [0.27, 0.41] & 1.0 & 49 \\
Oracle attention top-$k$ & 0.72 [0.56, 0.85] & 0.08 [0.04, 0.14] & 5.6 [3.6, 8.2] & 190 \\
Ixtli & 0.64 [0.57, 0.71] & 0.19 [0.15, 0.24] & 3.6 [2.7, 4.7] & 136 \\
\addlinespace
\multicolumn{5}{l}{\textit{$k = 256$}} \\
Random tiles & 0.50 [0.43, 0.57] & 0.34 [0.27, 0.41] & 1.0 & 195 \\
Oracle attention top-$k$ & 0.74 [0.65, 0.82] & 0.09 [0.05, 0.14] & 4.8 [3.6, 6.6] & 631 \\
Ixtli & 0.64 [0.58, 0.70] & 0.19 [0.15, 0.24] & 3.4 [2.7, 4.4] & 523 \\
\addlinespace
\multicolumn{5}{l}{\textit{$k = 4096$}} \\
Random tiles & 0.48 [0.43, 0.55] & 0.35 [0.29, 0.40] & 1.0 & 2,684 \\
Oracle attention top-$k$ & 0.58 [0.54, 0.64] & 0.26 [0.22, 0.31] & 2.2 [1.9, 2.5] & 4,805 \\
Ixtli & 0.53 [0.48, 0.58] & 0.30 [0.25, 0.34] & 2.0 [1.8, 2.4] & 5,001 \\
\bottomrule
\end{tabular}
}
\end{table}

\section{Cost}
\label{sec:supp_cost}

\sectionref{sec:cost} reports the compute of every method in FLOPs and its time per slide on a GPU and on three CPU cores.
This appendix states how both were measured.
Reading and encoding the tiles take most of the time of every method, which is why the time of Ixtli does not grow with the slide.

\begin{figure}[t]
  \centering
  \figpdf[\textwidth]{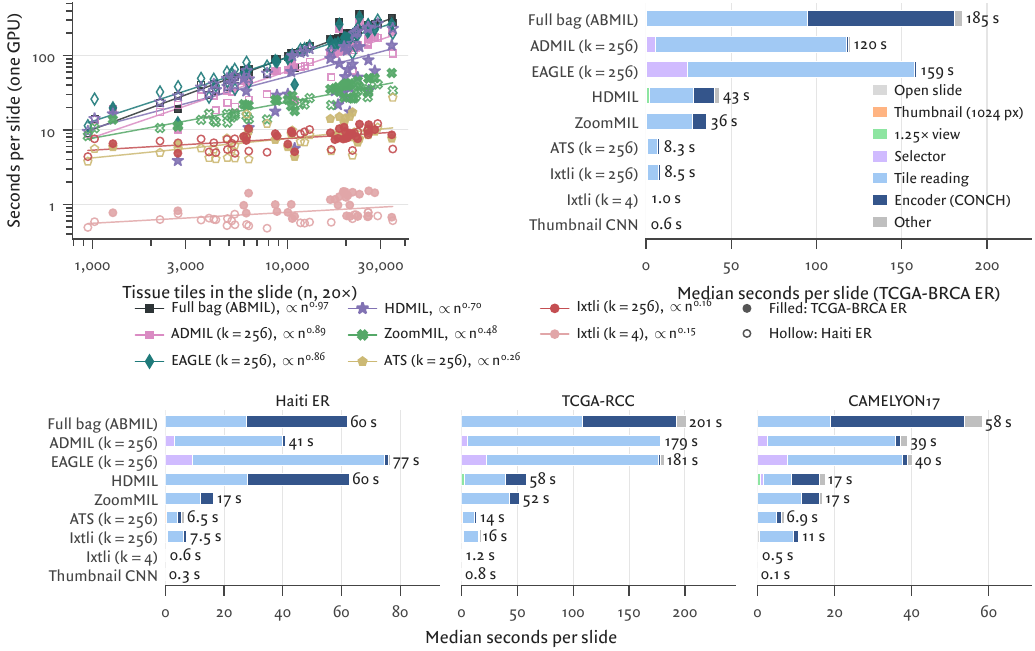}
  \caption{\textbf{Time per slide against slide size} (top left; filled markers TCGA-BRCA ER, hollow Haiti ER) and \textbf{its breakdown by stage}, medians, on TCGA-BRCA ER (top right) and on the other three slide datasets (bottom).}
  \label{fig:cost}
\end{figure}
\paragraph{Encoder passes and FLOPs.}
We measure the compute of a method on each test slide by its encoder passes and its FLOPs.
A pass is one forward of CONCH v1.5 at 448 px on one tile at any magnification, and costs 478 GFLOPs.
The full bag and the oracle attention top-$k$ encode the $N$ tiles of the slide at $20\times$, 14{,}784 on an average TCGA-BRCA ER slide and 9{,}591 on an average Haiti ER slide, and Ixtli, ATS, random tiles, the regular grid and the hematoxylin top-$k$ encode $k$ of them.
ZoomMIL encodes the $5\times$ cells of the tissue, 1{,}013 on an average TCGA-BRCA ER slide, and the tiles it zooms into at $10\times$ and $20\times$, 1{,}454 passes in all at 256 tiles.
HDMIL runs its lightweight network on a $1.25\times$ view of each tile position and encodes the tiles it keeps, 73\% of them on TCGA-BRCA ER.
ADMIL and EAGLE run PriorNet and CTransPath on each $20\times$ tile resized to 224 px and encode the $k$ tiles of highest score.
LRMIL encodes the $10\times$ tiles, 3{,}825 on an average TCGA-BRCA ER slide.
We count FLOPs with the counter of PyTorch~\cite{paszke2019pytorch}, two per multiply-add of matrix products, convolutions and attention, without the elementwise operations and normalizations.
The FLOPs of a method on a slide are its passes times the cost of a pass, plus those of its other networks, each counted once.
These are the U-Net of Ixtli on the 1024 px thumbnail (235 GFLOPs), the attention network of ATS on the same thumbnail (1.8 GFLOPs), PriorNet (0.77 GFLOPs per tile), CTransPath (8.99 GFLOPs per tile) and the attention network of CHIEF (1.3 MFLOPs per tile), the lightweight network of HDMIL (0.26 MFLOPs per view), the thumbnail CNN (153 GFLOPs) and the aggregator, counted at several bag sizes and fitted as a function of the tiles it reads, which adds at most 0.09 TFLOPs per slide.
\tableref{tab:main} and \figureref{fig:pareto,fig:pareto_others} report the mean over the test slides of every fold.

\paragraph{Wall-clock time.}
We time each method from the slide file to the prediction, with the tile coordinates of the slide known, since tissue segmentation and tiling precede every method alike.
Each method opens the slide, reads the thumbnail or the tiles it needs with OpenSlide from the closest pyramid level, encodes the tiles with CONCH v1.5 in batches of 64 with two reading processes, as the feature extraction of TRIDENT~\cite{zhang2025trident} does, and classifies the slide.
Before each method the slide file is dropped from the page cache, so that every method reads it from the file server.
The models are those of fold 0, and the times are medians over 30 of its test slides chosen at random, after one slide that warms up the GPU.
GPU times are measured on one NVIDIA A100 (40 GB) with three CPU cores, in float16 except for the CTransPath of EAGLE, which runs in float32 as in TRIDENT, on TCGA-BRCA ER, Haiti ER, TCGA-RCC and CAMELYON17.
The UBC-OCEAN images are PNG files without a pyramid and are not timed.
CPU times are measured without a GPU, in float32, on three cores of an Intel Xeon Silver 4214R node, for five of these slides of TCGA-BRCA ER and of Haiti ER.
The full bag is measured on the CPU too and takes 23 hours on a TCGA-BRCA ER slide.

\paragraph{Time per stage.}
\figureref{fig:cost} gives the time of every slide against its size and the median time of each stage on the four datasets.
For Ixtli at 256 tiles on a TCGA-BRCA ER slide, reading the tiles takes 6.3 s of the 8.5 s, the encoder 1.3 s, and the thumbnail and the U-Net 0.6 s.
At 4 tiles the thumbnail and the U-Net take a third to a half of Ixtli's time.
The time of the full bag and of HDMIL grows with the slide, and that of Ixtli does not, since on every dataset it is the time of reading and encoding 256 tiles.

\section{CAMELYON17 in detail}
\label{sec:supp_camelyon}

\sectionref{sec:camelyon} attributes the gap of Ixtli to the full bag on CAMELYON17 to lesions below the resolution of the thumbnail.
This appendix separates the slides by the size of their largest lesion and tests whether a thumbnail of twice the resolution or another head closes the gap.
The gap follows the size of the lesion, and neither change closes it.

\begin{figure}[t]
  \centering
  \figpdf[0.94\textwidth]{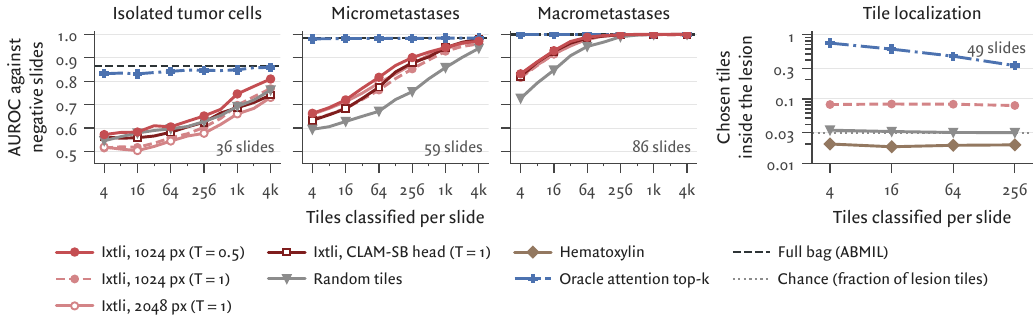}
  \caption{\textbf{CAMELYON17 by lesion size.} AUROC of the slides with isolated tumor cells, micrometastases and macrometastases against the negative slides, against the tiles classified, and the precision of the chosen tiles inside the annotated lesions.
  Ixtli at $T = 0.5$, the default, and at $T = 1$ with the 1024 px and the 2048 px thumbnail; the localization is that of the $T = 1$ run.}
  \label{fig:camelyon}
\end{figure}

\paragraph{Lesion sizes.}
The challenge labels every slide by its largest lesion, isolated tumor cells (at most 0.2 mm or fewer than 200 cells), micrometastasis (0.2 to 2 mm) or macrometastasis (more than 2 mm)~\cite{bandi2019camelyon17}.
\figureref{fig:camelyon} reports the AUROC of each group, 36, 59 and 86 slides, against the 318 negative slides, as fold means.
Pooled over the folds, with 95\% patient-bootstrap intervals, Ixtli at 256 tiles obtains 1.00 [0.99, 1.00] on macrometastases, 0.88 [0.81, 0.93] on micrometastases and 0.62 [0.53, 0.72] on isolated tumor cells, and the full bag 1.00, 0.98 [0.95, 1.00] and 0.81 [0.72, 0.89].
On the 49 annotated slides with metastases, the fraction of the chosen tiles that intersect a lesion is above that of random tiles for Ixtli and far below that of the oracle attention top-$k$, and it falls with the size of the lesion.
The CAMELYON17 slides are about 200{,}000 px on their long side, so at 1024 px a thumbnail pixel covers 48 $\mu$m of tissue and a $20\times$ tile is 2.7 pixels wide.
A cluster of isolated tumor cells spans at most four of these pixels, and a micrometastasis at most 40.

\begin{figure}[t]
  \centering
  \figpdf[\textwidth]{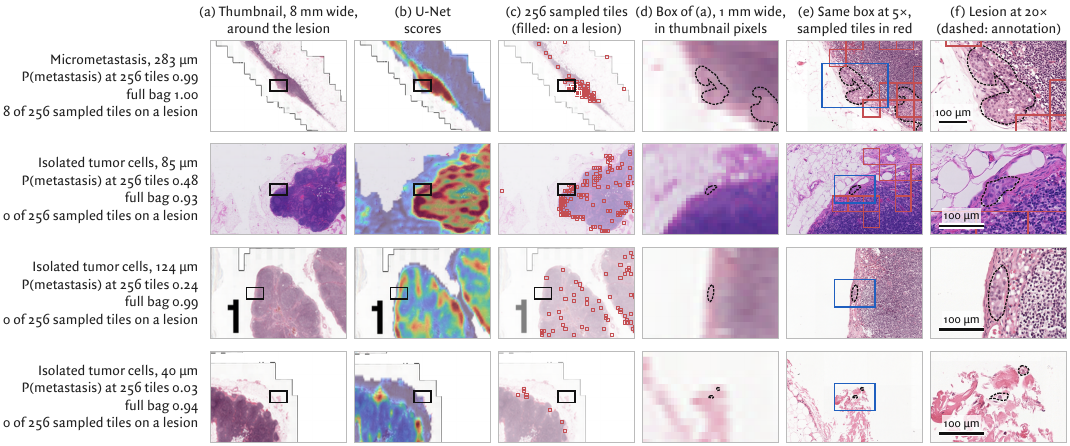}
  \caption{\textbf{A micrometastasis that Ixtli finds and three slides with isolated tumor cells}, shown as in \figureref{fig:lesions}.
  Eight of the 256 sampled tiles fall on the micrometastasis.  The annotated clusters of isolated tumor cells are one to five thumbnail pixels across, and none of the sampled tiles falls on them.}
  \label{fig:lesions_itc}
\end{figure}

\paragraph{Examples.}
\figureref{fig:lesions} shows a micrometastasis 0.3 mm long, about 4 by 6 thumbnail pixels, that Ixtli misses, and \figureref{fig:lesions_itc} shows one of the same length, about 11 by 6 pixels, that it finds, and three slides with isolated tumor cells, in clusters of 40 to 124 $\mu$m.
None of the 256 sampled tiles falls on these clusters.
At a probability of 0.5, averaged over the samples, Ixtli at 256 tiles called positive 38 of the 59 slides with micrometastases and 2 of the 36 with isolated tumor cells, where the full bag called 54 and 17.

\paragraph{Thumbnail resolution and head.}
At 2048 px a thumbnail pixel covers half as much tissue, and the AUROC barely moves.
At $T = 1$, the 2048 px thumbnail, with the same $336 \times 336$ score map, gives 0.883 at 256 tiles against 0.880 at 1024 px, 0.715 against 0.710 at 4 tiles, and by lesion group at 256 tiles 0.873 against 0.852 on micrometastases and 0.578 against 0.603 on isolated tumor cells.
On TCGA-BRCA ER the gain is 0.002 to 0.005 (\tableref{tab:ablation}).
With the instance loss of CLAM-SB in place of the gated-attention head, at $T = 1$, Ixtli gives 0.889 at 256 tiles and 0.709 at 4, within 0.05 of the gated-attention head in every lesion group.

\end{document}